\documentclass[10pt,twocolumn,letterpaper]{article}
\usepackage[pagenumbers]{cvpr}

\ifdefined\pdfminorversion\pdfminorversion=7\fi
\usepackage[T1]{fontenc}
\usepackage[utf8]{inputenc}
\usepackage{amsthm,mathtools,bm,mathrsfs}
\usepackage{array,tabularx,multirow}
\usepackage{algorithm,algpseudocode}
\usepackage{microtype,placeins,enumitem,needspace}
\usepackage{pgfplots}
\usepgfplotslibrary{groupplots}
\pgfplotsset{compat=1.16}

\definecolor{bicom}{HTML}{2A78D6}
\definecolor{ctx}{HTML}{A8A69F}

\newtheorem{theorem}{Theorem}

\newtheorem{proposition}{Proposition}
\newtheorem{lemma}{Lemma}
\theoremstyle{definition}
\newtheorem{assumption}{Assumption}

\definecolor{cvprblue}{rgb}{0.21,0.49,0.74}
\usepackage[pagebackref,breaklinks,colorlinks,allcolors=cvprblue]{hyperref}
\def\confName{CVPR}
\def\confYear{2027}
\title{Fusion-Conditioned Unimodal Learning Improves Multimodal Performance with Missing Modalities}

\author{
Haotian Zheng\\
Xiamen University\\
{\tt\small haotian@stu.xmu.edu.cn}
\and
Chendi Wang\\
Xiamen University\\
{\tt\small chendi.wang@xmu.edu.cn}
\and
Peiran Yu\\
University of Texas at Arlington\\
{\tt\small peiran.yu@uta.edu}
}

\hypersetup{
  pdftitle={Fusion-Conditioned Unimodal Learning Improves
  Multimodal Performance with Missing Modalities},
  pdfauthor={Haotian Zheng, Chendi Wang, Peiran Yu}
}

\begin{document}
\maketitle
\begin{abstract}
Missing modalities are common in real-world multimodal learning applications. Models therefore need features that support prediction from individual modalities while remaining effective when combined with other modalities. A natural solution is to train each modality-specific model independently and then combine their representations. However, we observe that even when each encoder achieves its best single-modality performance with its own classifier, the learned features may still discard information essential for multimodal fusion.
To address this issue, we investigate how to learn modality-specific encoders that preserve information useful for fusion while maintaining strong predictive performance when modalities are missing. To this end, we propose Bilevel Conditional Optimization for Multimodal Learning (BiCOM) to connect single-modality learning with multimodal fusion.
BiCOM alternates between two steps: (1) freezing the current fusion classifier and training auxiliary encoders to estimate how much each main encoder's single-modality loss could be reduced; and (2) updating the main encoders and fusion classifier using penalties on these gaps together with the full-input loss. This encourages the learned features to support both single-modality prediction and multimodal fusion.
Our experiments demonstrate that BiCOM performs well under missing-modality settings. Specifically, when one randomly selected modality is missing in half of the test examples, BiCOM ranks first on three of five benchmarks and achieves the highest average macro-F1 among nine methods, exceeding the best baseline average by 1.54 macro-F1 points.
Moreover, with complete inputs, BiCOM is the only method to rank among the top two on all five benchmarks and also achieves the highest average macro-F1, demonstrating that BiCOM matches or outperforms leading methods even when all modalities are available.
\end{abstract}

\section{Introduction}\label{sec:introduction}

In action recognition, emotion recognition, and sentiment analysis,
different modalities often provide complementary information.
For example, a speaker's tone may reveal an emotion, while a subtle
facial expression can distinguish emotions that sound alike.
However, standard joint training (Joint) updates the modality encoders
and fusion head using only the final multimodal prediction loss.
Good multimodal performance therefore does not ensure that each modality encoder has learned to fully exploit the information available in its corresponding modality~\cite{peng2022ogm}. When audio suffices for most examples,
the model can perform well even if the visual encoder overlooks useful facial cues.
This limitation matters when a modality is missing or provides
little useful information at test time \cite{DBLP:conf/cvpr/0002R0T022}.

To address this imbalance, some methods adjust encoder gradients
according to each modality's contribution to
prediction~\cite{li2023agm,peng2022ogm}. However, a poor prediction score from a single modality may reflect either
incomplete learning by its encoder or limited information about
the label in its input. Comparing modality scores therefore does not tell us
how much each encoder can still improve~\cite{wei2024diagnosing}.
Other methods directly supervise each
modality~\cite{kontras2024mlgm,wei2024mmpareto} or use the loss
achieved with its own classifier as a
reference~\cite{fernando2026mimo}. Such a reference, however, may
favor features that predict well independently but add little
information in fusion. This raises our central question:
\emph{\emph{How can we coordinate single-modality learning and
multimodal fusion so that modality encoders preserve
predictive information for individual modalities while
remaining effective for joint prediction?}}

\begin{figure*}[t]
    \centering
    \begin{subfigure}[b]{0.68\textwidth}
        \centering
        \includegraphics[width=\linewidth]
        {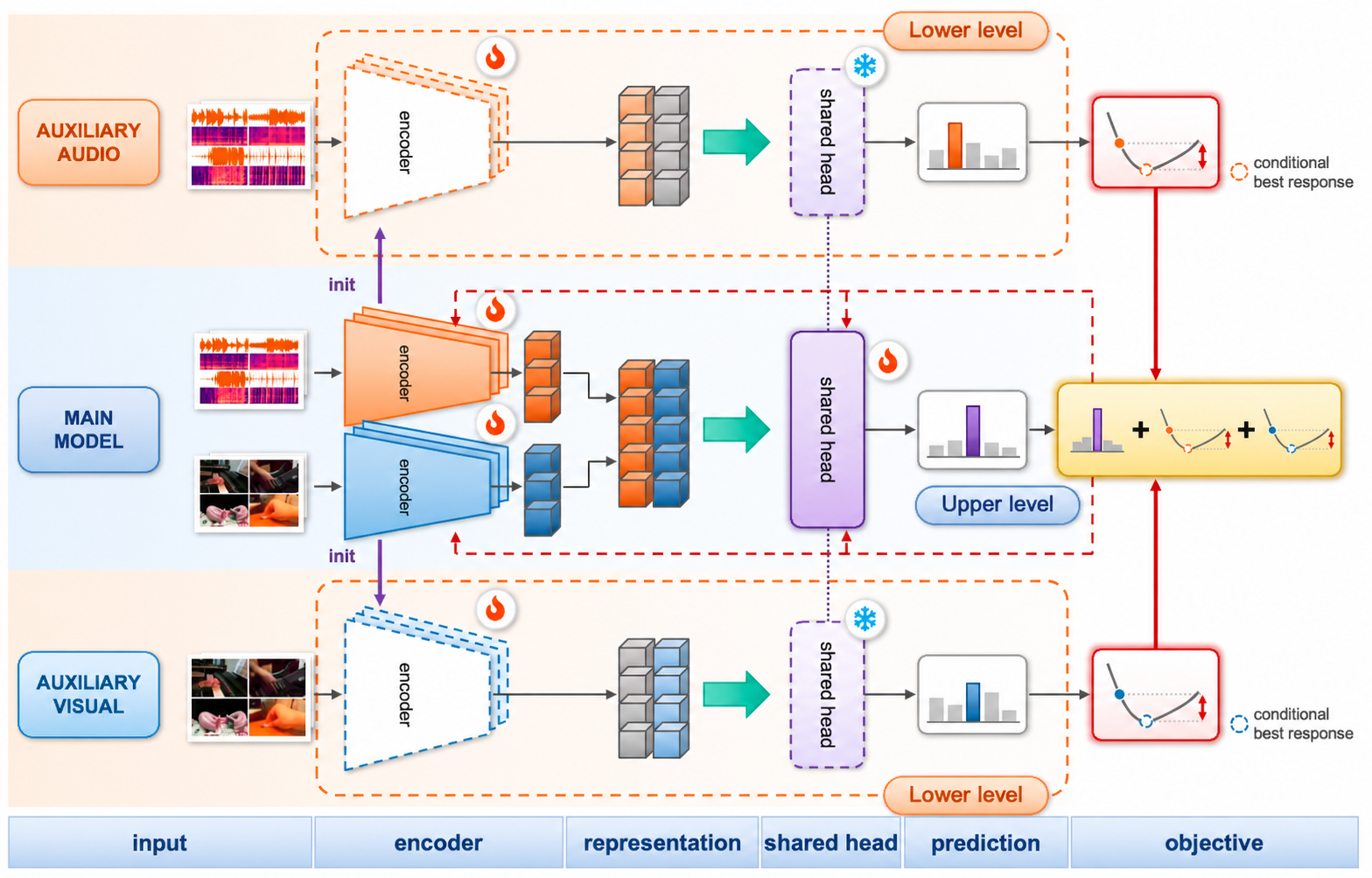}
        \caption{BiCOM training.}
        \label{fig:bicom_workflow}
    \end{subfigure}\hfill
    \begin{subfigure}[b]{0.25\textwidth}
        \centering
        \includegraphics[width=\linewidth]
        {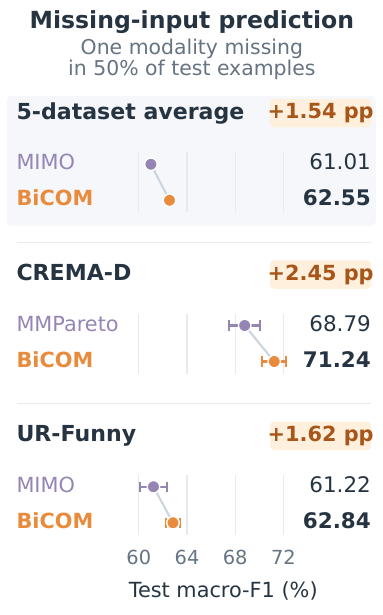}
        \caption{Missing-input prediction.}
        \label{fig:bicom_results}
    \end{subfigure}

    \caption{BiCOM training and prediction with incomplete inputs.
    Experimental details are provided in the experiments section.}
    \label{fig:bicom_overview}
\end{figure*}

To address this problem, we propose \textbf{Bi}level \textbf{C}onditional
\textbf{O}ptimization for \textbf{M}ultimodal Learning (\textbf{BiCOM}), a bilevel algorithm
that uses the current fusion head to assess and guide each encoder's
improvement (Figure \ref{fig:bicom_overview}).
At the lower level, BiCOM keeps the current fusion head fixed and
trains a copy of each encoder to predict from its modality alone.
Comparing the original encoder with its trained copy through the
same head estimates how much the original encoder could still
reduce its prediction loss.
At the upper level, BiCOM updates the original encoders and the
fusion head to improve prediction with all modalities, while also
reducing each encoder's single-modality loss toward that achieved
by its copy.
Alternating these two steps gives each modality encoder a training target
based on what it can achieve through the current fusion head,
and updates the modality encoder as the head changes.

\begin{figure}[!t]
  \centering
  \includegraphics[width=.90\columnwidth]{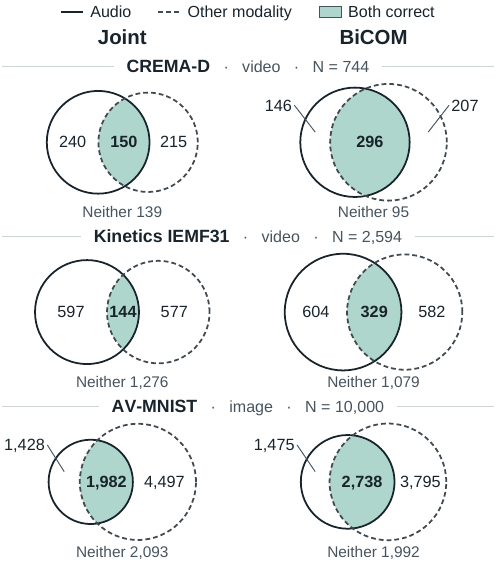}
\caption{\textbf{BiCOM improves prediction from individual modalities.}
The shaded overlap shows examples that each modality can classify
correctly on its own. Details are provided in
Section~\ref{sec:experiments}.}
  \label{fig:intro-crema-overlap}
\end{figure}

Figure~\ref{fig:intro-crema-overlap} shows a direct benefit of BiCOM over joint training alone:
more test examples can be classified correctly using only one modality
alone. Compared with standard joint training, BiCOM increases
this count from 150 to 296 on CREMA-D, from 144 to 329 on
Kinetics-Sounds (IEMF31 split), and from 1,982 to 2,738 on AV-MNIST.
These gains show that BiCOM enables correct prediction on more
examples regardless of which modality is missing.
BiCOM also achieves strong macro-F1 performance with complete inputs,
ranking among the top two methods on all five benchmarks. Moreover, when half
the test examples lose one randomly selected modality, it ranks first
on three benchmarks as depicted in Figure \ref{fig:bicom_results}.
The details are provided in Section \ref{sec:experiments}.
We summarize our contributions below.

\noindent\textbf{Our contributions}
\begin{enumerate}

  \item \textbf{Even individually optimal encoders can discard information
needed for fusion.}
We prove that encoders can achieve optimal single-modality
performance without preserving all the information useful
for fusion. In our construction, both independently optimal
encoders retain only the stronger predictive information
shared across modalities. Consequently, the second encoder
discards complementary information available only in its
modality and useful for fusion. Once discarded, this
information cannot be recovered even by an optimal fusion
head (Theorem~\ref{thm:softmax}).

\item \textbf{BiCOM improves both single-modality and multimodal
prediction.}
We propose BiCOM, a bilevel algorithm that alternates between
two coupled optimization steps to jointly learn modality
encoders and a fusion head (Figure~\ref{fig:bicom_overview}).
At the lower level, BiCOM fixes the current fusion head
and trains auxiliary encoders to estimate the achievable
single-modality losses. At the upper level, it updates
the main encoders and fusion head by minimizing the
full-input prediction loss together with penalties on
the estimated single-modality loss gaps.
These two steps are repeated throughout training:
as the fusion head evolves, the single-modality targets
change, which in turn guides subsequent updates of
the encoders and fusion head.
Our theory supports this design: training through a
suitable shared head can preserve complementary
information that independent training would discard
(Theorem~\ref{thm:softmax}).

\item \textbf{BiCOM achieves the best average performance across
five benchmarks.}
We compare BiCOM with eight representative multimodal learning
baselines, including standard joint training and methods
designed to improve or balance modality-specific learning.
Among these nine methods, BiCOM achieves the highest average
macro-F1 both with complete inputs and when half the test
examples lose one randomly chosen modality
(Tables~\ref{tab:benchmark} and \ref{tab:missing}).
With complete inputs, BiCOM is the only method that ranks
among the top two on all five benchmarks. Under missing
inputs, it ranks first on CREMA-D, UR-Funny, and AV-MNIST
(Figure~\ref{fig:bicom_results}).
To further assess the learned representations, we freeze
the modality encoders and train separate linear classifiers
on their features (linear probes). The results show that
BiCOM learns more predictive single-modality features
(Section~\ref{sec:single-input}).
Moreover, when the visual modality is completely missing,
BiCOM outperforms MIMO by 10.73 macro-F1 points on AV-MNIST
(Table~\ref{tab:r2-readouts}).

\end{enumerate}


\subsection{Related Work}

\noindent\textbf{Balanced multimodal learning.}
Balanced methods adjust encoder updates to address unequal
modality contributions. OGM-GE and AGM modulate gradients based
on each modality's contribution~\cite{peng2022ogm,li2023agm},
while MSLR assigns modality-specific learning
rates~\cite{yao2022rates}. However, a small contribution may
reflect either insufficient learning or limited input information.
Other methods assess feature separability~\cite{wei2024diagnosing},
weight modalities by prediction variance~\cite{wei2025arl},
or modify supervision by remixing examples~\cite{ma2025remix}
or reshaping labels~\cite{ma2026bmlr}.
Complementary to these balancing strategies, BiCOM adopts a bilevel formulation that decouples unimodal learning from multimodal fusion, evaluating each encoder's potential to improve prediction under a fixed fusion head without requiring manually specified modality-balancing weights.

\noindent\textbf{Unimodal supervision and multimodal fusion.}
Unimodal supervision trains encoders that fusion may overlook.
MLGM and MMPareto coordinate unimodal and fused losses by
adjusting gradient magnitudes and seeking updates that reduce
both losses, respectively~\cite{kontras2024mlgm,wei2024mmpareto}.
MLA and IGM alternate encoder training through a shared
classifier: MLA combines predictions by uncertainty at
inference, while IGM modifies gradient projection to keep
the classifier learning~\cite{zhang2024mla,jiang2025igm}.
DGL separates encoder and fusion-module
updates~\cite{wei2025dgl}.
Related to these methods, BiCOM also promotes unimodal learning,
but couples it directly with multimodal fusion through a shared
head trained on complete inputs, which then guides each encoder's
single-modality learning.
MIMO uses each encoder's best loss with its own classifier
as a reference, prioritizing the largest loss gap while
retaining the fused objective~\cite{fernando2026mimo}.
Section~\ref{sec:theory} shows that encoders with limited
capacity can each reach this optimum by retaining only
strong shared information, losing complementary information
that even an optimal fusion classifier cannot recover.
Unlike MIMO's independent unimodal classifiers, BiCOM
alternates between training the shared fusion head on complete
inputs and optimizing individual encoders with the head and
missing-input placeholders fixed. This makes unimodal learning
dependent on the evolving fusion model, encouraging encoders
to preserve complementary rather than redundant information.


\noindent\textbf{Bilevel and penalty-based optimization.}
Bilevel optimization has been widely used in machine learning
for nested problems such as hyperparameter optimization and
meta-learning, where an outer objective depends on the solution
of an inner optimization problem.
Existing approaches handle this dependency through iterative
or implicit differentiation~\cite{ji2021bilevel},
while value-function methods~\cite{liu2021value,liu2022bome}
and first-order penalty and smoothing
methods~\cite{shen2023penalty,kwon2023first,lu2024first,lu2025tsp}
reformulate lower-level optimality using loss gaps.
BiCOM applies this framework to couple unimodal learning
with multimodal fusion.

\section{Motivation: Independent Training Can Discard Information}
\label{sec:theory}

As discussed above, improving prediction from each modality alone does not necessarily improve their combined prediction.
An encoder may retain information that another modality already provides, while discarding information useful for fusion.
We use the same data and encoder architectures to compare two ways of training. In the first, each encoder is trained
together with its own classifier. In the second, each encoder
uses the model's fusion classifier to predict from its own
modality alone, while that classifier is kept fixed.
For each approach, we study the encoders that achieve the lowest loss: what information they retain and how well the
model predicts when their features are combined.
We then explain why improving each encoder is not enough:
the fusion classifier must also learn to combine their features
using all modalities together. These two tasks motivate
BiCOM's two levels of training.

\subsection{A counterexample: losing information needed for fusion}
\label{sec:formulation}

We consider a prediction task with $m$ modalities.
Let $X_i$ be the input from modality $i$,
$X=(X_1,\ldots,X_m)$ the inputs from all modalities,
and $Y$ the target label.
We first define how the same fusion classifier makes predictions
using either all $m$ modalities or a single modality.
Each encoder produces features $Z_i=f_i(X_i;\theta_i)$,
where $f_i$ is the encoder for modality $i$ and $\theta_i$
denotes its trainable parameters.
We write $\Theta=(\theta_1,\ldots,\theta_m)$ for all encoder
parameters and $Z_\Theta=(Z_1,\ldots,Z_m)$ for their features.

Let $h_{\theta_h}$ be the fusion classifier, where $\theta_h$
denotes its trainable parameters.
For placeholder vectors $\zeta_i$,
we collect the classifier parameters and all placeholder
vectors in $s=(\theta_h,\zeta_1,\ldots,\zeta_m)$.
When only modality $i$ is available, the classifier receives
its features $z$ and placeholders for all other modalities.
We denote this prediction by
$
h_s^{(i)}(z)
=
h_{\theta_h}(\zeta_1,\ldots,\zeta_{i-1},
z,\zeta_{i+1},\ldots,\zeta_m).
$
$h_s^{(i)}$ uses the same fusion classifier, with only
modality $i$ providing observed features.

With prediction loss $\ell$, the complete-input and
single-modality losses are
\begin{equation}
\begin{aligned}
 L_{\mathrm{fuse}}(s,\Theta)
 &=\mathbb E\,\ell(h_{\theta_h}(Z_\Theta),Y),\\
 L_i(u,s)
 &=\mathbb E\,\ell(h_s^{(i)}(f_i(X_i;u)),Y),
\end{aligned}
\label{eq:single}
\end{equation}
where $u$ denotes a candidate set of parameters for encoder $i$.
Here, $L_{\mathrm{fuse}}$ measures prediction loss using all $m$
modalities, whereas $L_i$ measures prediction loss using only
modality $i$, with the other modalities replaced by placeholders.
With the head and placeholders fixed, define the lowest
attainable single-modality loss and the gap from the current loss:
\begin{equation}
\begin{aligned}
 v_i(s)&=\min_{u\in\mathcal D_i} L_i(u,s), G_i(s,\Theta)&=L_i(\theta_i,s)-v_i(s).
\end{aligned}
\label{eq:gap}
\end{equation}
Here $\mathcal D_i$ is the encoder's parameter space.
The gap $G_i$ measures how much the loss could decrease by
changing only encoder $i$.
An encoder attaining $v_i(s)$ is called a
\emph{conditional best response}.
A standalone optimum instead minimizes single-modality
prediction loss using a separate classifier, with both
the encoder and that classifier trained together.

We use a simple counterexample to show that making each encoder
optimal on its own does not guarantee the best prediction when
their features are combined.
Let $\xi_1$ and $\xi_2$ be independent standard Gaussian variables.
The first modality observes $X_1=\xi_1$, while the second observes
$X_2=(\xi_1,\xi_2)$.
To make the effect of limited capacity explicit, each encoder
is linear and outputs a single scalar:
$
 Z_1=\vartheta\xi_1
$
and
$
 Z_2=\omega_1\xi_1+\omega_2\xi_2,
$
where $\vartheta,\omega_1,\omega_2\in\mathbb R$ are unrestricted,
allowing the second encoder to retain either variable or any
linear combination of the two.
With the same inputs and capacity, we show that training through
a suitable shared head preserves complementary information
that independent training discards.

Let the binary labels $Y_1,Y_2\in\{-1,1\}$ depend on
$\xi_1$ and $\xi_2$, respectively.
Their pair $Y=(Y_1,Y_2)\in\{-1,1\}^2$
defines four classes.
The posterior class probabilities follow a softmax with logits
$a\alpha_1\xi_1+b\alpha_2\xi_2$ for class $(a,b)$, where
$\alpha_1>\alpha_2>0$.
Thus, the stronger predictive information is shared through
$\xi_1$, while only the second modality contains $\xi_2$.
Each independently trained encoder has a linear softmax
classifier with unrestricted weights and no bias terms.
For training through a shared head, assume the admissible
choices of $s$ include $s^\star$, with zero placeholders
and logits $a\alpha_1z_1+b\alpha_2z_2$.

\begin{theorem}[Information lost at standalone optima]
\label{thm:softmax}
At every standalone optimum, both representations are nonzero
multiples of the shared cue $\xi_1$.
At $s^\star$, the unique conditional best responses give
$(Z_1,Z_2)=(\xi_1,\xi_2)$ and attain minimum possible expected
cross-entropy given the complete inputs.
Let $R_{\mathrm{ind}}$ be the lowest fused cross-entropy
obtainable from independently optimal encoders using any
measurable fusion classifier.
Let $R_{\mathrm{cond}}$ be the lowest fused cross-entropy
over admissible choices of $s$, with each encoder minimizing
$L_i(\cdot,s)$.
Then we have
\begin{equation}
R_{\mathrm{ind}}-R_{\mathrm{cond}}
=I(Y_2;\xi_2)>0,
\label{eq:ce-sep}
\end{equation}
where $I(Y_2;\xi_2)$ is the mutual information between
$Y_2$ and $\xi_2$.
Thus, independently optimal encoders can lead to a strictly
higher fusion loss, even with an optimal fusion classifier.
\end{theorem}

The theorem shows that making each encoder optimal on its own
does not guarantee the best prediction after fusion.
At their standalone optima, both encoders retain only $\xi_1$,
so $\xi_2$ is lost. Even an optimal fusion classifier therefore
has no information about $Y_2$.
With $s^\star$ fixed, minimizing each encoder's single-modality
loss instead yields $(Z_1,Z_2)=(\xi_1,\xi_2)$, allowing fusion
to use complementary information from the two encoders.
Compared with independent training, the full-input cross-entropy
is strictly lower by $I(Y_2;\xi_2)>0$, the mutual information
between $Y_2$ and the previously discarded variable $\xi_2$.
Section~\ref{sec:single-input} evaluates prediction from each
learned encoder alone.
The classification proof and the corresponding regression
example are given in Appendices~\ref{app:ce-separation}
and~\ref{app:sq-separation}, respectively.

\subsection{How to learn the shared head for fusion?}
\label{sec:risk-control}

The example above uses a fixed head chosen to preserve complementary
information. In practice, the model must learn a head under
which the encoders' features work well together.
The following decomposition separates the loss that encoder
improvement can remove from the loss that remains under a
fixed head.

Consider a head that predicts a label tuple
$y=(y_1,\ldots,y_m)$ with probability
$\prod_i q_{i,s}(y_i\mid z_i)$, where each $q_{i,s}$ is a
softmax distribution over a finite label set.
For fixed $s$, finite single-modality losses, and attained
minima in~\eqref{eq:gap}, we decompose
\begin{equation}
 L_{\mathrm{fuse}}(s,\Theta)-H(Y\mid X)
 =\sum_i G_i(s,\Theta)+\Delta_{\mathrm{ce}}(s).
 \label{eq:ce-risk}
\end{equation}
Here, $H(Y\mid X)$ is the minimum possible cross-entropy
given all inputs.
The gap $G_i(s,\Theta)=L_i(\theta_i,s)-v_i(s)$ measures how
much modality $i$'s loss could decrease by improving its
encoder while keeping the classifier and placeholders fixed.
The remaining term
$\Delta_{\mathrm{ce}}(s)=
\inf_{\widetilde\Theta}
L_{\mathrm{fuse}}(s,\widetilde\Theta)-H(Y\mid X)$
measures the gap between the best fusion loss achievable
with this fixed classifier and the ideal loss, even after
all encoders have been optimized within their allowed
capacity (Appendix~\ref{app:product}).

Under this head structure, reducing $\sum_i G_i$ lowers the
full-input loss for a fixed $s$.
However, all gaps can be zero while $\Delta_{\mathrm{ce}}(s)$
remains positive: each encoder is optimal under the current
classifier, but the fused prediction still falls short of
the best possible performance.
The gaps therefore tell us how much the encoders can improve
under a given classifier, but cannot by themselves tell us
which classifier to use.

This motivates the two levels of BiCOM.
The lower level determines the lowest single-modality loss
each encoder can achieve with the classifier and placeholders
fixed, providing a target for encoder learning.
The upper level chooses the classifier according to how well
these encoders predict with all modalities.
As the classifier changes, each encoder's target changes
with it. This connects learning from individual modalities
to the quality of their combined prediction.
Section~\ref{sec:method} develops this training procedure.
\ifcsname c@bicomalgorithm\endcsname\else
  \newcounter{bicomalgorithm}
\fi

\section{Bilevel training with conditional best responses}\label{sec:method}
Section~\ref{sec:theory} motivates learning each encoder
through the fusion classifier and training that classifier
with complete inputs. We now turn these two requirements
into BiCOM's training objective and update procedure,
illustrated in Figure~\ref{fig:bicom_overview}.

\subsection{Learning the head that sets the reference}\label{sec:penalty-relaxation}



Our findings in Theorem~\ref{thm:softmax} and
Section~\ref{sec:risk-control} motivate the following
bilevel problem, where $\mathcal S$ and
$\mathcal D=\prod_i\mathcal D_i$ are the parameter
domains of $s$ and $\Theta$:
\begin{equation}
\begin{aligned}
\min_{s\in\mathcal S,\,\Theta\in\mathcal D}\quad&
L_{\mathrm{fuse}}(s,\Theta)\\
\text{s.t.}\quad&
\theta_i\in\operatorname*{arg\,min}_{u_i\in\mathcal D_i}
L_i(u_i,s),\quad i=1,\ldots,m.
\end{aligned}
\label{eq:bilevel}
\end{equation}
The lower level minimizes each encoder's single-modality
loss while keeping the shared fusion head fixed, where
$u_i$ denotes the parameters of an auxiliary unimodal encoder.
This strengthens the coupling between unimodal learning
and multimodal fusion by using the shared fusion head
to guide encoder optimization.
However, optimal encoders under a fixed fusion head
do not necessarily yield optimal fused predictions.
The upper level therefore minimizes the fusion loss
of the full multimodal model.
Under this formulation, we measure each encoder's room
for improvement by the gap between its current
single-modality loss and the minimum achievable
under the fixed fusion head.

To solve this coupled optimization problem \eqref{eq:bilevel}, we relax the lower-level constraints by penalizing the loss
gaps $G_i$ in \eqref{eq:gap}, encouraging the model to reduce
these gaps together with the full-input prediction loss:
\begin{equation}
\Phi_{\rho,p}(s,\Theta)
=L_{\mathrm{fuse}}(s,\Theta)
+\sum_i\rho_i G_i(s,\Theta)^p,
\label{eq:penalty}
\end{equation}
where $\rho_i\geq 0$ controls the penalty strength and
$p\geq 1$ determines how each gap is weighted.

For $p=1$, each gap enters the objective linearly. If the lower-level losses are independent of the shared fusion head, their minimum values become constants, reducing the penalty to standard unimodal auxiliary supervision. BiCOM instead maintains fusion-dependent references, coupling unimodal learning with the evolving fusion model. However, the linear penalty does not account for differences in gap magnitudes. We therefore use $p=2$ to place greater emphasis on larger gaps. Specifically, the squared penalty scales each gap's gradient by $2\rho_iG_i$, so its influence decreases as the encoder approaches its current target.
Appendix~\ref{app:penalty} provides the linear-case derivation and the feasibility analysis for the squared penalty.

\subsection{Training Process}\label{sec:alternating-updates}

BiCOM optimizes the penalized objective in
Section~\ref{sec:penalty-relaxation} by alternating
between auxiliary encoder training and main-model
updates, as summarized in Algorithm~\ref{alg:bicom}.
The auxiliary encoders estimate the lower-level minima
under the fixed fusion head, while the main model
is updated using the fusion loss and estimated
modality-specific gaps.

\noindent\textbf{Lower-level training.}
To estimate the loss gaps in \eqref{eq:penalty}, we train
auxiliary encoders $u_i$ without updating the main encoders
$\theta_i$. Each $u_i$ shares the architecture of
$\theta_i$ and is initialized from it before lower-level
optimization. With the shared fusion head fixed,
we perform $T$ updates on $u_i$ and use its final
single-modality loss as an estimate of the lower-level
minimum. The resulting auxiliary loss is then used
to compute the estimated gap $G_i$ on batch $C_k$.

\noindent\textbf{Upper-level training.}
We update the main encoders $\Theta$ and shared fusion
parameters $s$ by minimizing the penalized objective
in \eqref{eq:penalty}.
For the squared penalty ($p=2$), the gradients
are approximated using the trained auxiliary encoders $u_i$:
\begin{equation}
\begin{aligned}
\nabla_s \Phi_{\rho,2}
&\!\approx \!\!\nabla_s L_{\mathrm{fuse}}
\!+\! 2\sum_{i=1}^m \rho_i G_i
\left[
\nabla_s L_i(\theta_i,s)
\!-\!\partial_s L_i(u_i,s)
\right]\\
\nabla_{\theta_i} \Phi_{\rho,2}
&\!\approx\!\! \nabla_{\theta_i} L_{\mathrm{fuse}}
+ 2\rho_i G_i
\nabla_{\theta_i} L_i(\theta_i,s).
\end{aligned}
\label{eq:envelope}
\end{equation}
During the main-model update, the auxiliary encoders
$u_i$ are held fixed, so the gradients do not require
differentiation through lower-level optimization.
Unlike conventional multimodal training, these gradients
incorporate modality-specific, gap-dependent penalty terms
that jointly guide the updates of the shared fusion head
and main encoders. This is the key difference from existing multimodal training methods: the modality-specific, gap-dependent penalty terms guide the updates of both the shared fusion head and main encoders.

Algorithm~\ref{alg:bicom} alternates between
lower-level auxiliary encoder training and
upper-level main-model updates until matching the termination criterion.

\begin{figure}[t]
\centering
\begin{minipage}{\linewidth}
\refstepcounter{bicomalgorithm}\label{alg:bicom}
\hrule\smallskip
\textbf{Algorithm \thebicomalgorithm}\quad BiCOM 
\smallskip\hrule\smallskip
\small

\textbf{Input:} Training data, initial parameters
$(s^0,\Theta^0)$, training steps $K$, inner steps $T$,
penalty weights $\rho_i$.

\smallskip
\textbf{For} $k=0,\ldots,K-1$:
\begin{enumerate}
\setlength{\itemsep}{3pt}
\setlength{\topsep}{2pt}
\setlength{\parsep}{0pt}

\item \textbf{Lower-level update.}
For each modality $i$, initialize
$u_i \leftarrow \theta_i^k$ and perform $T$
updates to minimize $\widehat L_i(u_i,s^k)$,
with $s^k$ fixed.

\item \textbf{Gap estimation.}
On batch $C_k$, compute
\[
\widehat G_i(s,\Theta)=
\widehat L_i(\theta_i,s;C_k)
-\widehat L_i(u_i,s;C_k).
\]

\item \textbf{Upper-level update.}
Update $(s^k,\Theta^k)$ to $(s^{k+1},\Theta^{k+1})$
by one optimizer step on
\[
\widehat L_{\mathrm{fuse}}(s,\Theta;C_k)
+\sum_{i=1}^m \rho_i\widehat G_i(s,\Theta)^2,
\]
holding $u_i$ fixed during differentiation.

\end{enumerate}
\textbf{End for}

\smallskip
\textbf{Return:} Main model $(s^K,\Theta^K)$.
\smallskip\hrule
\end{minipage}
\end{figure}


\section{Experiments}\label{sec:experiments}
\begin{table*}[t]
\centering
\caption{\textbf{Fusion performance with missing modalities.}
Test macro-F1 (\%) when half of the test examples
have one missing modality.
Results are mean $\pm$ standard deviation over five seeds.
The average weights all five datasets equally.
Bold and underlined values indicate the best and
second-best results in each column.}
\label{tab:missing}
\small
\setlength{\tabcolsep}{2pt}
\begin{tabular*}{\textwidth}{@{}l@{\extracolsep{\fill}}rrrrrr@{}}
\toprule
Method & CREMA-D & Kinetics-Sounds & MOSI & UR-Funny & AV-MNIST & Average \\
\midrule
Joint & $64.19\pm0.90$ & $47.28\pm1.41$ & $62.56\pm1.58$ & $60.24\pm1.78$ & $61.85\pm0.21$ & $59.22$ \\
Multi-Loss & $67.46\pm2.02$ & $51.14\pm1.44$ & $62.39\pm2.65$ & $60.73\pm1.59$ & $61.89\pm0.34$ & $60.72$ \\
MIMO & $66.22\pm1.35$ & $\mathbf{54.14}\pm0.90$ & $61.95\pm1.16$ & $\underline{61.22}\pm1.15$ & $61.53\pm0.29$ & $\underline{61.01}$ \\
MLA & $65.12\pm1.66$ & $51.35\pm1.86$ & $60.11\pm3.65$ & $59.63\pm0.91$ & $61.70\pm0.24$ & $59.58$ \\
MMPareto & $\underline{68.79}\pm1.28$ & $50.99\pm0.86$ & $62.26\pm2.52$ & $59.99\pm0.26$ & $62.14\pm0.22$ & $60.83$ \\
MLGM & $68.19\pm2.41$ & $49.73\pm1.18$ & $\underline{63.03}\pm1.25$ & $60.69\pm1.18$ & $61.91\pm0.38$ & $60.71$ \\
OGM-GE & $62.39\pm1.63$ & $47.91\pm1.52$ & $62.49\pm0.81$ & $61.04\pm1.00$ & $61.85\pm0.47$ & $59.14$ \\
Modality dropout & $66.07\pm2.50$ & $50.62\pm1.33$ & $\mathbf{63.36}\pm1.47$ & $60.57\pm1.43$ & $\underline{62.86}\pm0.11$ & $60.70$ \\
BiCOM & $\mathbf{71.24}\pm1.00$ & $\underline{53.07}\pm0.98$ & $62.60\pm0.88$ & $\mathbf{62.84}\pm0.61$ & $\mathbf{63.02}\pm0.21$ & $\mathbf{62.55}$ \\
\bottomrule
\end{tabular*}
\end{table*}
We evaluate BiCOM from four perspectives. We first test
its robustness when modalities are missing
(Section~\ref{sec:missing}, Table~\ref{tab:missing}),
and then examine how well the trained fusion head
predicts using only one modality
(Section~\ref{sec:single-modality-fusion},
Table~\ref{tab:crema-single}).
We also evaluate performance with all modalities
available (Section~\ref{sec:complete-missing},
Table~\ref{tab:benchmark}).
Finally, we freeze the encoders and train new linear
classifiers to assess whether BiCOM improves the
learned representations themselves
(Section~\ref{sec:single-input}, Figure~\ref{fig:probe}).

\subsection{Setup}\label{sec:setup}

We consider 5 tasks: emotion recognition (CREMA-D~\cite{cao2014crema}),
action recognition (Kinetics-Sounds IEMF31~\cite{kay2017kinetics}),
sentiment classification from text and audio (MOSI~\cite{zadeh2016mosi}),
humor detection from audio, video and text (UR-Funny~\cite{hasan2019ur}),
and digit classification from audio and images (AV-MNIST~\cite{vielzeuf2018}).
Within each dataset, methods use the same data and encoder architectures.

\noindent\textbf{Baselines.} We compare BiCOM with joint training (Joint),
auxiliary unimodal supervision (Multi-Loss), MIMO~\cite{fernando2026mimo},
MLA~\cite{zhang2024mla}, MMPareto~\cite{wei2024mmpareto},
MLGM~\cite{kontras2024mlgm}, and OGM-GE~\cite{peng2022ogm}. We also include modality dropout, which randomly drops input modalities during training. CREMA-D and Kinetics-Sounds use AGM-based audio/visual
processing and late fusion~\cite{li2023agm}.

\noindent\textbf{Selection and reporting.}
We use the same grid-search protocol for all methods,
selecting the best hyperparameters based on validation performance.
We report test macro-F1 (\%) over seeds 999--1003.
The benchmark tables give means and sample standard
deviations; differences are in percentage points (pp).
On MOSI, five validation folds grouped by video determine
the configuration and training length.
The final runs use the original training split for
the median of the five selected epochs (nine for BiCOM).
For the other tasks, each run's validation score
selects its checkpoint.
Appendix~\ref{app:round2} gives the selection
protocols and comparisons.

\subsection{BiCOM improves prediction with missing modalities}
\label{sec:missing}

We randomly select half of each test set
and remove one uniformly chosen modality from each
selected example, leaving the remaining examples intact.
All methods and seeds use the same missing-input pattern
within each dataset. We evaluate the trained fusion
models on the full test set. BiCOM and modality dropout
use learned missing-modality features, while
other methods replace missing features with their
training-set means.

BiCOM achieves the highest average score of 62.55, followed by MIMO at 61.01 (Table~\ref{tab:missing}). It ranks first on CREMA-D, UR-Funny, and AV-MNIST, second on Kinetics-Sounds, and third on MOSI.
The improvement is particularly evident on CREMA-D. While MLGM exceeds BiCOM by 0.75 points with complete inputs, BiCOM achieves 71.24 under missing inputs, outperforming the closest baseline, MMPareto, by 2.45 points. On AV-MNIST, BiCOM significantly outperforms all seven conventional baselines after Holm correction, while its advantage over modality dropout is smaller (63.02 vs. 62.86, adjusted $p=0.093$). On UR-Funny, BiCOM leads the runner-up by 1.62 points, although the difference is not statistically significant after correction (adjusted $p=0.124$). Kinetics-Sounds and MOSI are the exceptions, where MIMO and modality dropout achieve the highest scores, respectively.

\subsection{Single-modality prediction with the fusion head}\label{sec:single-modality-fusion}

We further evaluate the same models when only one modality is
available for every test example. As shown in
Table~\ref{tab:crema-single}, BiCOM achieves the highest
macro-F1 among all nine methods on CREMA-D for both
audio-only (60.31) and video-only (65.85) prediction,
outperforming the strongest baseline by 4.53 and 5.83
points, respectively. These results show that the
improvement extends beyond the partially missing-input
setting: the trained fusion head can make substantially
better use of either modality on its own.

\begin{table}[t]
\centering
\caption{\textbf{CREMA-D with only one input.}
Test macro-F1 (\%) using the trained fusion head,
mean $\pm$ SD over five seeds.}
\label{tab:crema-single}
\small
\setlength{\tabcolsep}{3pt}
\begin{tabular*}{\columnwidth}{@{}l@{\extracolsep{\fill}}rr@{}}
\toprule
Method & Audio only & Video only\\
\midrule
Joint & $51.43\pm2.02$ & $46.89\pm2.55$\\
Multi-Loss & $53.81\pm3.82$ & $57.72\pm3.49$\\
MIMO & $51.76\pm1.72$ & $54.56\pm3.69$\\
MLA & $53.38\pm3.37$ & $55.93\pm3.50$\\
MMPareto & $55.78\pm2.01$ & $60.02\pm2.40$\\
MLGM & $49.71\pm5.74$ & $59.18\pm3.84$\\
OGM-GE & $47.23\pm3.61$ & $45.66\pm2.25$\\
Modality dropout & $54.44\pm4.83$ & $57.10\pm1.10$\\
BiCOM & $\mathbf{60.31}\pm1.35$ & $\mathbf{65.85}\pm1.47$\\\bottomrule
\bottomrule
\end{tabular*}
\end{table}

On UR-Funny, BiCOM improves audio-only prediction
with the trained fusion head by 19.56 points over
Joint (33.39 vs.\ 52.95), substantially exceeding
its 2.82-point gain when all modalities are available.
On AV-MNIST, BiCOM also improves audio-only prediction
over Joint by 5.23 points (42.19 vs.\ 36.96).
Notably, BiCOM and MIMO achieve similar audio linear
probe scores (42.30 vs.\ 41.95), yet BiCOM's trained
fusion head outperforms MIMO by 10.73 points when
only audio is available.
These results highlight BiCOM's ability to better
utilize unimodal information through the shared
fusion head (Appendix Tables~\ref{tab:urfunny-avmnist}).

\subsection{Prediction with complete inputs}\label{sec:complete-missing}
\begin{table*}[t]
\centering
\caption{\textbf{Multimodal prediction with all modalities available.}
We evaluate test macro-F1 (\%) using complete inputs
across five datasets. Results are reported as mean $\pm$ standard deviation
over five seeds, with the average computed equally
across datasets. Bold and underlined values indicate the best and
second-best results in each column.}
\label{tab:benchmark}
\small
\setlength{\tabcolsep}{2pt}
\begin{tabular*}{0.8\textwidth}{@{}l@{\extracolsep{\fill}}rrrrrr@{}}
\toprule
Method & CREMA-D & Kinetics-Sounds & MOSI & UR-Funny & AV-MNIST & Average \\
\midrule
Joint & $75.73\pm1.57$ & $57.64\pm1.46$ & $69.59\pm1.40$ & $61.45\pm1.23$ & $71.68\pm0.25$ & $67.22$ \\
Multi-Loss & $76.99\pm1.65$ & $60.79\pm0.97$ & $69.22\pm2.59$ & $62.02\pm1.76$ & $72.01\pm0.30$ & $68.21$ \\
MIMO & $77.27\pm1.55$ & $\mathbf{63.10}\pm0.93$ & $68.68\pm1.41$ & $\underline{62.71}\pm1.86$ & $72.07\pm0.21$ & $\underline{68.77}$ \\
MLA & $72.42\pm1.23$ & $58.89\pm1.75$ & $66.38\pm4.82$ & $60.77\pm0.96$ & $70.40\pm0.17$ & $65.77$ \\
MMPareto & $76.72\pm1.82$ & $60.91\pm0.96$ & $69.07\pm3.00$ & $61.39\pm0.94$ & $72.01\pm0.21$ & $68.02$ \\
MLGM & $\mathbf{79.16}\pm2.14$ & $59.95\pm0.32$ & $\mathbf{70.86}\pm1.65$ & $61.61\pm1.06$ & $71.87\pm0.27$ & $68.69$ \\
OGM-GE & $73.37\pm1.53$ & $57.79\pm1.42$ & $69.60\pm1.11$ & $61.98\pm1.26$ & $\underline{72.11}\pm0.32$ & $66.97$ \\
Modality dropout & $74.22\pm1.40$ & $59.93\pm0.80$ & $70.37\pm1.79$ & $61.31\pm0.81$ & $71.93\pm0.18$ & $67.55$ \\
BiCOM & $\underline{78.41}\pm1.37$ & $\underline{62.42}\pm1.03$ & $\underline{70.68}\pm1.01$ & $\mathbf{64.26}\pm0.59$ & $\mathbf{72.14}\pm0.36$ & $\mathbf{69.58}$ \\
\bottomrule
\end{tabular*}
\end{table*}

The previous subsection demonstrated BiCOM's improved robustness to missing modalities. We next evaluate whether it also maintains strong multimodal fusion performance when all modalities are available. As  Table~\ref{tab:benchmark} shows, BiCOM achieves the highest five-dataset average of 69.58, followed by MIMO at 68.77, and is the only method ranking among the top two on all five tasks.
Its clearest advantage appears on UR-Funny, where BiCOM outperforms Joint by 2.82 points across all five seeds (Holm-adjusted $p=0.016$) and MIMO by 1.55 points (adjusted $p=0.082$). The improvements over Joint, MLA, MMPareto, MLGM, and OGM-GE are statistically significant after correction. BiCOM also ranks first on AV-MNIST, while MLGM leads on CREMA-D and MOSI, and MIMO leads on Kinetics-Sounds.
Together with the missing-input results, these findings demonstrate that BiCOM achieves improved robustness without sacrificing complete-input fusion performance, supporting the benefit of its bilevel design.

\subsection{BiCOM learns better unimodal encoders}
\label{sec:single-input}
We further investigate whether BiCOM improves
individual encoders independently of the trained
fusion head. To this end, we freeze each encoder
and train a new linear classifier on its features
to evaluate single-modality prediction performance.

\begin{figure*}[t]
\centering
\includegraphics[width=0.8\textwidth]{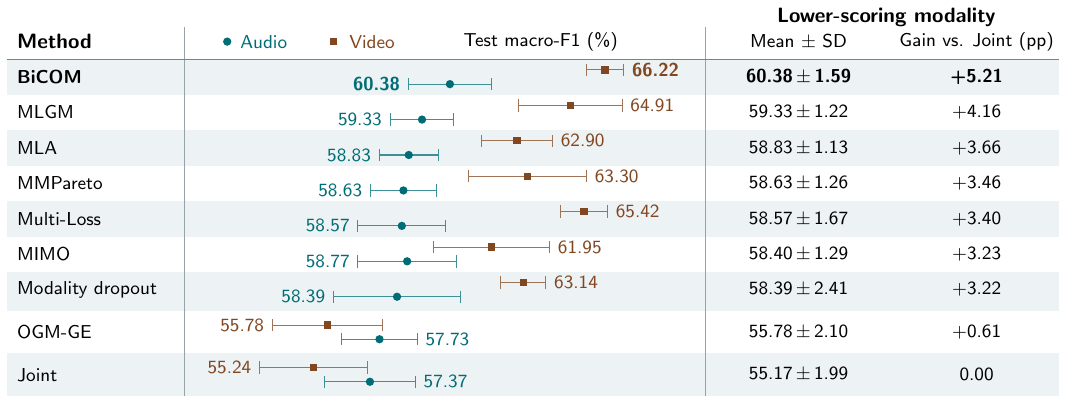}
\caption{\textbf{Linear probes on frozen CREMA-D encoders.}
Circles (audio) and squares (video) show mean test macro-F1
over five seeds, with whiskers indicating sample SD.
Methods are ranked by their lower-scoring modality,
computed by taking the lower of the two scores in each
seed and then averaging. The last two columns report
this mean $\pm$ SD and the gain over Joint (pp).}
\label{fig:probe}
\label{fig:probe-modalities}
\label{fig:weaker-probe}
\end{figure*}

BiCOM ranks first for both encoders on CREMA-D
(Figure~\ref{fig:probe}). The video probe scores 66.22,
followed by Multi-Loss at 65.42. The audio probe scores 60.38,
followed by MLGM at 59.33. Joint scores 55.24 on video and 57.37
on audio.
To assess the lower-scoring modality, we take the
lower of the two probe scores for each seed and
average across five seeds.
As shown in Figure~\ref{fig:probe},
BiCOM achieves the highest score of 60.38,
improving upon Joint (55.17) by 5.21 points
and exceeding the second-best method, MLGM (59.33).
Results across all five datasets are provided in
Appendix Table~\ref{tab:r2-weaker}.
On UR-Funny, BiCOM improves audio linear-probe macro-F1
by 8.84 points over Joint.

\subsection{Ablation studies}

\noindent\textbf{Bilevel loss-target estimation.}
We evaluate the contribution of BiCOM's bilevel training
by replacing its single-modality loss targets with fixed
values obtained from separately trained single-modality
models. With bilevel target estimation, mean complete-input
macro-F1 improves from 71.48 to 74.21 on CREMA-D
(+2.74 points) and from 60.05 to 62.17 on Kinetics-Sounds
(+2.12 points), with gains in all five paired runs on both
datasets. These results support adapting the loss targets
to the evolving fusion head rather than keeping them fixed.
Further details are provided in Appendix~\ref{sec:reference-schemes}.
\noindent\textbf{Penalty choice.}
We compare BiCOM's squared penalty with a linear penalty
and MIMO-style log-sum-exp, using the same bilevel loss
targets and validation-tuned penalty weights. On CREMA-D,
the squared penalty achieves the highest complete-input
macro-F1 ($78.41\pm1.37$), outperforming the linear
penalty ($75.11\pm1.41$) and log-sum-exp
($74.21\pm1.51$) in all five seeds. This supports
using squared gaps to emphasize larger deviations while
reducing their influence as the encoders approach
their targets.
\noindent\textbf{Hyperparameter sensitivity.}
We examine the penalty weight $\rho$ and the number of
lower-level updates $T$ on CREMA-D. With $T=5$,
validation macro-F1 increases from 75.97 at $\rho=0.3$
to 80.28 at $\rho=1$, with little change at $\rho=3$
(80.23). Fixing $\rho=1$, using $T=3,5,10$ yields
79.22, 80.28, and 80.05, respectively. In a separate
three-seed validation comparison, $T=5$ outperforms
$T=10$ in every run ($80.04\pm0.33$ vs.
$77.75\pm2.11$). We therefore use $\rho=1$ and
$T=5$ on CREMA-D.

\section{Conclusion}\label{sec:conclusion}

Effective multimodal learning requires more than strong
unimodal predictors. Our theory shows that even independently
optimal encoders can discard complementary information
that no fusion head can recover. Our risk analysis further
separates encoder suboptimality from the fusion head's
residual approximation error. Thus, strengthening or
balancing modalities alone cannot ensure effective fusion.
BiCOM addresses this mismatch through bilevel conditional
optimization. Its lower level estimates each encoder's
achievable single-modality loss under the current fusion
head, while its upper level jointly updates the encoders
and head to reduce these gaps alongside the complete-input
loss. As the fusion head evolves, so do the targets guiding
individual encoders, aligning unimodal learning with their
roles in fusion.
Across five benchmarks, BiCOM achieves the highest average
macro-F1 with complete inputs  and partially missing
inputs, exceeding the strongest baselines. Compared with Joint,
BiCOM improves audio-only prediction through the trained
fusion head by 19.56 points on UR-Funny and 5.23 points
on AV-MNIST, despite nearly identical audio linear-probe
scores on the latter. These findings suggest that
unimodal reliability and multimodal integration can
reinforce each other.

\label{maintext:end}

\section*{LLM Usage Statement}

OpenAI ChatGPT was used to assist with manuscript
organization, language editing, 
arithmetic checks, and preparation of LaTeX and figures.
Correctness diagrams were redrawn from existing experimental
records. No new training runs or experimental measurements
were generated using the tool. The authors remain
responsible for all scientific claims and reported results.

{
\small
\bibliographystyle{ieeenat_fullname}
\bibliography{references,ref}
}
\clearpage
\appendix
\section*{Reproducibility statement}
Appendix~\ref{app:proofs} gives complete proofs for the separation and risk results, followed by the penalty and finite-response analysis. Appendices~\ref{app:experiments}--\ref{app:continuation} provide recorded settings, complete repeated comparisons, readout metrics, correctness counts, and continuation results. The accompanying source reproduces the manuscript and its presentation figures, not the training implementation.
\section*{Ethics statement}
The experiments use existing multimodal benchmarks, including recordings of human behavior. Emotion, humor, and sentiment labels should not be treated as reliable measurements of an individual's internal state or as validation for consequential deployment. No new participant study is reported.

\section{Proofs and technical details}\label{app:proofs}

\newcommand{\bicomrestates}[2]{\par\medskip\noindent
  \textbf{Theorem~\ref{#1}} \textit{(#2).}\enspace}
\newcommand{\bicomstep}[1]{\textit{#1}}

\subsection{Comparison values and scope}\label{app:comparison}
Let $X=(X_1,\ldots,X_m)$ and $Y$ denote the input modalities and target.
Encoder $i$ has parameters $\theta_i\in\mathcal D_i\subseteq\mathbb R^{d_i}$
and produces $Z_i=f_i(X_i;\theta_i)\in\mathbb R^{d_{z,i}}$. Write
$\Theta=(\theta_i)_i\in\mathcal D=\prod_i\mathcal D_i$ and
$Z_\Theta=(Z_i)_i$. The shared context $s=(\theta_h,\zeta_1,\ldots,\zeta_m)
\in\mathcal S$ specifies the prediction head $h_{\theta_h}$ and the feature
$\zeta_i$ used when modality $i$ is absent.
The full-input population loss is
$L_{\mathrm{fuse}}(s,\Theta)=\mathbb E\,\ell(h_{\theta_h}(Z_\Theta),Y)$.
In $L_i(u_i,s)$, the head receives $f_i(X_i;u_i)$ at input $i$ and $\zeta_j$
at every input $j\ne i$. Holding $s$ fixed gives the best attainable loss
$v_i(s)=\min_{u_i\in\mathcal D_i}L_i(u_i,s)$ and the gap
$G_i(s,\Theta)=L_i(\theta_i,s)-v_i(s)$. Assume finite losses and attained
conditional minima. The standalone reference fits a private prediction
head from the class $\mathcal H_i^{\mathrm{ind}}$:
\begin{equation}\label{eq:standalone}
\begin{aligned}
 J_i(\theta_i)&=\inf_{\tilde h\in\mathcal H_i^{\mathrm{ind}}}
          \mathbb E\,\ell(\tilde h(Z_i),Y),\\
 \mathcal O_i&=\operatorname*{arg\,min}_{\theta_i\in\mathcal D_i}
          J_i(\theta_i).
\end{aligned}
\end{equation}
The fusion benchmarks are
\begin{align}
 R_{\mathrm{read}}(\Theta)
   &=\inf_{g\in\mathcal G}\mathbb E\,\ell(g(Z_\Theta),Y),\label{ap:eq:read}\\
 R_{\mathrm{ind}}
   &=\inf_{\Theta\in\mathcal O_1\times\cdots\times\mathcal O_m}
           R_{\mathrm{read}}(\Theta),\label{ap:eq:ind}\\
 R_{\mathrm{cond}}
   &=\inf_{\substack{s\in\mathcal S,\ \Theta\in\mathcal D\\
                      G_i(s,\Theta)=0\ \forall i}}
      L_{\mathrm{fuse}}(s,\Theta),\label{ap:eq:cond}\\
 R_{\mathrm{same}}(s)
   &=\inf_{\widetilde\Theta\in\mathcal D}
      L_{\mathrm{fuse}}(s,\widetilde\Theta),\label{ap:eq:same}
\end{align}
where $\mathcal G$ contains all measurable heads with the appropriate
prediction range and finite risk. An independent reference may therefore
reoptimize an unrestricted fusion head, but only from its retained
representations. The private-head class defining $\mathcal O_i$ is linear
for regression and bias-free linear softmax for classification, as
specified below. All logarithms are natural; $\langle\cdot,\cdot\rangle$
is the Euclidean inner product and $\top$ denotes transpose. The symbol
$T$ remains reserved for the inner-loop step count.

The following detailed statements retain the conditional values, explicit
gaps, and Bayes decompositions behind the main-text conclusions. They are
population, objective-level results. They neither assert convergence to a
favorable shared head nor compare against every finite-penalty standalone
objective; an algorithm may leave its exact standalone optimum. The
capacity assumption is a one-dimensional linear representation, not an
arbitrary scalar nonlinear encoder.

\subsection{Proof of the squared-loss separation}\label{app:sq-separation}
Let $\xi_1,\xi_2$ be independent standard Gaussian variables and
$\alpha_1>\alpha_2>0$. The two modalities are $X_1=\xi_1$ and
$X_2=(\xi_1,\xi_2)$. Their scalar linear encoders are
\begin{equation}\label{ap:eq:bottleneck}
\begin{aligned}
 Z_1&=\vartheta\xi_1, &\theta_1&=\vartheta\in\mathbb R,\\
 Z_2&=\omega_1\xi_1+\omega_2\xi_2, &\theta_2&=(\omega_1,\omega_2)\in\mathbb R^2.
\end{aligned}
\end{equation}
The target and loss for regression are
\begin{equation}\label{ap:eq:sq-loss}
 \begin{aligned}
  Y&=(\alpha_1\xi_1,\alpha_2\xi_2)\in\mathbb R^2,\\
  \ell(\widehat y,y)&=\tfrac12\|\widehat y-y\|^2,
 \end{aligned}
\end{equation}
where $\widehat y,y\in\mathbb R^2$ are a prediction and a target value.
Each private head is an arbitrary linear map from one real number to
$\mathbb R^2$:
\[
 \mathcal H_i^{\mathrm{ind}}=\{z\mapsto cz:c\in\mathbb R^2\}.
\]
The vector $c$ is optimized independently for each modality. The
admissible shared-context family is assumed to contain the zero-mask
context $s_{\mathrm{sq}}^\star=(\theta_{h,\mathrm{sq}}^\star,0,0)$ with
\begin{equation}\label{ap:eq:sq-head}
 h_{\theta_{h,\mathrm{sq}}^\star}(z_1,z_2)
       =(\alpha_1 z_1,\alpha_2 z_2).
\end{equation}
This head assigns the two representations to different output coordinates.

\begin{theorem}[Strict separation for squared loss]\label{thm:regression}
\normalfont
\textit{Under \eqref{ap:eq:bottleneck}--\eqref{ap:eq:sq-head},
the following statements hold.}
\begin{enumerate}
\item[(i)] \emph{Every independently optimal encoder pair retains only $\xi_1$:}
\begin{equation}\label{ap:eq:sq-opt}
 \begin{aligned}
 \mathcal O_1&=\mathbb R\setminus\{0\},\\
 \mathcal O_2&=\{(\omega_1,0):\omega_1\ne0\}.
 \end{aligned}
\end{equation}
\emph{Both standalone minimum losses are $\alpha_2^2/2$. For every
$\Theta\in\mathcal O_1\times\mathcal O_2$, even an arbitrary measurable
fusion head has best risk $R_{\mathrm{read}}(\Theta)=\alpha_2^2/2$.}
\item[(ii)] \emph{At the same fixed context $s_{\mathrm{sq}}^\star$, the
unique conditional responses are}
\begin{equation}\label{ap:eq:sq-response}
 \begin{aligned}
 \Theta^\star&=(1,(0,1)),\\
 Z_1&=\xi_1,\qquad Z_2=\xi_2.
 \end{aligned}
\end{equation}
\emph{The lower-level values are $v_1(s_{\mathrm{sq}}^\star)=\alpha_2^2/2$
and $v_2(s_{\mathrm{sq}}^\star)=\alpha_1^2/2$. For every encoder tuple $\Theta$,}
\begin{equation}\label{ap:eq:sq-gaps}
 \begin{aligned}
 G_1(s_{\mathrm{sq}}^\star,\Theta)&=\tfrac{\alpha_1^2}{2}(\vartheta-1)^2,\\
 G_2(s_{\mathrm{sq}}^\star,\Theta)&=\tfrac{\alpha_2^2}{2}
               \bigl(\omega_1^2+(\omega_2-1)^2\bigr).
 \end{aligned}
\end{equation}
\item[(iii)] \emph{The comparison values satisfy}
\begin{equation}\label{ap:eq:sq-values}
 R_{\mathrm{ind}}=\frac{\alpha_2^2}{2}>0=R_{\mathrm{cond}}.
\end{equation}
\emph{Moreover, at the displayed shared head,}
\begin{equation}\label{ap:eq:sq-identity}
 L_{\mathrm{fuse}}(s_{\mathrm{sq}}^\star,\Theta)
 =G_1(s_{\mathrm{sq}}^\star,\Theta)+G_2(s_{\mathrm{sq}}^\star,\Theta).
\end{equation}
\emph{Thus conditional best responses attain zero fused risk.}
\end{enumerate}
\end{theorem}

\paragraph{Why the conditional response retains the missing signal.}
The second modality independently prefers the stronger signal because its
private head must predict both output coordinates through one scalar.
The shared head in \eqref{ap:eq:sq-head} instead makes its second path
responsible for the second coordinate. Its conditional loss is
$\alpha_1^2/2+\alpha_2^2[\omega_1^2+(\omega_2-1)^2]/2$:
retaining $\xi_1$ now increases the reducible term, whereas retaining
$\xi_2$ decreases it. The loss $\alpha_1^2/2$ that this path cannot reduce
cancels in its conditional gap. Thus the crucial change is the role
assigned by the shared head, not additional representation capacity.
The proof follows below.

\begin{proof}[Proof of Theorem~\ref{thm:regression}]
First consider the second modality. Write $Z=\omega_1\xi_1+\omega_2\xi_2$
and suppose $(\omega_1,\omega_2)\ne(0,0)$. For a private coefficient
vector $c\in\mathbb R^2$, expanding the risk gives
\[
\begin{aligned}
 \tfrac12\mathbb E\|cZ-Y\|^2
 &=\tfrac12\bigl[(\omega_1^2+\omega_2^2)\|c\|^2\\
 &\quad-2c^\top(\alpha_1\omega_1,\alpha_2\omega_2)
                 +\alpha_1^2+\alpha_2^2\bigr].
\end{aligned}
\]
The unique minimizing head is $c=(\alpha_1\omega_1,\alpha_2\omega_2)/
(\omega_1^2+\omega_2^2)$. Substitution yields
\begin{equation}\label{ap:eq:J2}
 J_2(\omega_1,\omega_2)=\frac{\alpha_2^2}{2}
    +\frac{\alpha_1^2-\alpha_2^2}{2}\,
         \frac{\omega_2^2}{\omega_1^2+\omega_2^2}.
\end{equation}
Since $\alpha_1>\alpha_2$, the minimum is attained exactly when
$\omega_2=0$ and $\omega_1\ne0$. At the zero encoder,
$J_2(0,0)=(\alpha_1^2+\alpha_2^2)/2$, so it is not optimal. For the
first modality, every $\vartheta\ne0$ permits the private prediction
$(\alpha_1\xi_1,0)$, with loss $\alpha_2^2/2$; the zero encoder again
has the larger loss. This proves \eqref{ap:eq:sq-opt} and the standalone values.

For any such independently optimal pair, both representations are nonzero
multiples of $\xi_1$. They therefore generate precisely the information in
$\xi_1$. Because $\xi_2$ is independent of $\xi_1$,
\[
 \mathbb E[Y\mid Z_\Theta]=(\alpha_1\xi_1,0).
\]
For any measurable fusion prediction $g(Z_\Theta)$ of finite squared risk,
conditional expectation gives the decomposition
\[
\begin{aligned}
 \mathbb E\|Y-g(Z_\Theta)\|^2
   &=\mathbb E\|Y-\mathbb E[Y\mid Z_\Theta]\|^2\\
   &\quad+\mathbb E\|\mathbb E[Y\mid Z_\Theta]-g(Z_\Theta)\|^2.
\end{aligned}
\]
Hence $R_{\mathrm{read}}(\Theta)=\alpha_2^2/2$, even without a linearity
restriction on $g$.

At the context $s_{\mathrm{sq}}^\star$, the two conditional losses are
\[
\begin{aligned}
 L_1(\vartheta,s_{\mathrm{sq}}^\star)
 &=\frac{\alpha_2^2}{2}+\frac{\alpha_1^2}{2}(\vartheta-1)^2,\\
 L_2((\omega_1,\omega_2),s_{\mathrm{sq}}^\star)
 &=\frac{\alpha_1^2}{2}
 +\frac{\alpha_2^2}{2}\bigl(\omega_1^2+(\omega_2-1)^2\bigr).
\end{aligned}
\]
Both quadratic coefficients are positive. Their unique minimizers, values,
and gaps are therefore those in part (ii). Expanding the fused loss gives
exactly the sum of the two gaps in \eqref{ap:eq:sq-gaps}. In particular,
the displayed conditional response has zero fused loss and is feasible for
\eqref{ap:eq:cond}. Nonnegativity of squared loss implies $R_{\mathrm{cond}}=0$.
Together with the preceding independent lower bound, this proves part (iii).
\end{proof}

\subsection{Proof of the orthogonal-output risk identity}\label{app:orthogonal}
The risk identity extends beyond this example. Consider an arbitrary
square-integrable target $Y\in\mathbb R^{d_y}$, where $d_y$ is the output
dimension, with the squared loss in \eqref{ap:eq:sq-loss}. Fix a context
$s$ whose head is
\begin{equation}\label{ap:eq:orthogonal}
\begin{aligned}
 h_{\theta_h}(z_1,\ldots,z_m)&=\sum_{i=1}^{m}W_i z_i,\\
 W_i\in\mathbb R^{d_y\times d_{z,i}},&\qquad W_i^\top W_j=0\quad(i\ne j).
\end{aligned}
\end{equation}
Thus the head maps distinct modalities into mutually orthogonal output
subspaces. This assumption does not require the inputs or the
representations to be independent. The masks $\zeta_i$ may be arbitrary
fixed vectors. Assume $\mathbb E\|W_i Z_i\|^2<\infty$ for the admissible
encoders and that all lower minima are attained.

Let $\mu_Y(X)=\mathbb E[Y\mid X]$ denote the conditional mean, and define
the unrestricted Bayes squared-loss risk and the fixed-head approximation
error by
\begin{equation}\label{ap:eq:sq-bayes}
\begin{aligned}
 R_{\mathrm{Bayes}}^{\mathrm{sq}}
    &=\tfrac12\mathbb E\|Y-\mu_Y(X)\|^2,\\
 \Delta_{\mathrm{sq}}(s)&=R_{\mathrm{same}}(s)-R_{\mathrm{Bayes}}^{\mathrm{sq}}\ge 0.
\end{aligned}
\end{equation}

\begin{theorem}[Squared-loss risk identity under orthogonal output paths]\label{thm:orthogonal}
\normalfont
\emph{Under the preceding assumptions, $R_{\mathrm{same}}(s)$ is attained
and every admissible encoder tuple satisfies}
\begin{equation}\label{ap:eq:same-sq}
 L_{\mathrm{fuse}}(s,\Theta)-R_{\mathrm{same}}(s)=\sum_{i=1}^{m}G_i(s,\Theta).
\end{equation}
\emph{Equivalently,}
\begin{equation}\label{ap:eq:excess-sq}
 L_{\mathrm{fuse}}(s,\Theta)-R_{\mathrm{Bayes}}^{\mathrm{sq}}
   =\sum_{i=1}^{m}G_i(s,\Theta)+\Delta_{\mathrm{sq}}(s).
\end{equation}
\emph{In particular, if there is an admissible tuple $\Theta^\dagger$ with
$h_{\theta_h}(Z_{\Theta^\dagger})=\mu_Y(X)$ almost surely, then
$\Delta_{\mathrm{sq}}(s)=0$. In that case, $G_i(s,\Theta)\le\varepsilon_i$
for nonnegative tolerances $\varepsilon_i$ implies excess Bayes risk at
most $\sum_i\varepsilon_i$.}
\end{theorem}

The same-head identity needs no strong convexity or uniqueness of the
encoder responses. Its Bayes interpretation additionally requires that the
fixed head and the permitted encoders can represent the conditional mean.
The proof follows below.

\begin{proof}[Proof of Theorem~\ref{thm:orthogonal}]
Orthogonality gives $\langle W_iZ_i,W_jZ_j\rangle=0$ and
$\langle W_iZ_i,W_j\zeta_j\rangle=0$ for $i\ne j$, pointwise. Thus
\[
\begin{aligned}
 L_{\mathrm{fuse}}(s,\Theta)
 &=\tfrac12\mathbb E\|Y\|^2\\
 &\quad+\sum_{i=1}^m\bigl(\tfrac12\mathbb E\|W_iZ_i\|^2-
                                   \mathbb E\langle Y,W_iZ_i\rangle\bigr),\\
 L_i(\theta_i,s)&=\tfrac12\mathbb E\|W_iZ_i\|^2-
                                     \mathbb E\langle Y,W_iZ_i\rangle\\
 &\quad+\tfrac12\mathbb E\Bigl\|Y-\sum_{j\ne i}W_j\zeta_j\Bigr\|^2 .
\end{aligned}
\]
Consequently, $L_{\mathrm{fuse}}(s,\Theta)-\sum_i L_i(\theta_i,s)$ is
independent of $\Theta$. Choose, for each modality, any minimizing response
$\theta_i^\star\in\arg\min_{u_i}L_i(u_i,s)$. The product-domain assumption
makes $\Theta^\star=(\theta_i^\star)_{i=1}^m$ admissible. Subtracting the
two fused risks gives
\[
\begin{aligned}
 L_{\mathrm{fuse}}(s,\Theta)-L_{\mathrm{fuse}}(s,\Theta^\star)
 &=\sum_i\bigl(L_i(\theta_i,s)-L_i(\theta_i^\star,s)\bigr)\\
 &=\sum_iG_i(s,\Theta)\ge 0.
\end{aligned}
\]
Thus $\Theta^\star$ attains $R_{\mathrm{same}}(s)$ and proves
\eqref{ap:eq:same-sq}. Adding $\Delta_{\mathrm{sq}}(s)$ gives
\eqref{ap:eq:excess-sq}.

Finally, the conditional-mean decomposition of squared loss shows that any
predictor of $Y$ from $X$ has risk at least $R_{\mathrm{Bayes}}^{\mathrm{sq}}$,
with equality whenever it equals $\mu_Y(X)$ almost surely. A realizing
encoder tuple therefore makes $\Delta_{\mathrm{sq}}(s)=0$. Substituting
$G_i\le\varepsilon_i$ proves the last assertion.
\end{proof}

\subsection{A Gaussian log-partition inequality}\label{app:gaussian}
Let $\xi\sim\mathcal N(0,1)$ be a generic standard Gaussian variable and define
\begin{equation}\label{ap:eq:psi}
 \psi(r)=\mathbb E\log\cosh(r\xi),\qquad r\in\mathbb R.
\end{equation}
The function $\psi$ is used only in the classification proof.

\begin{lemma}\label{ap:lem:psi}
The function $\psi$ is even, twice continuously differentiable, and
strictly convex. Its derivatives are
\[
\begin{aligned}
 \psi'(r)&=\mathbb E[\xi\tanh(r\xi)],\\
 \psi''(r)&=\mathbb E[\xi^2\operatorname{sech}^2(r\xi)]>0,
\end{aligned}
\]
where $\tanh r=(e^r-e^{-r})/(e^r+e^{-r})$ and
$\operatorname{sech}r=1/\cosh r$. For any $c,d\in\mathbb R$,
\begin{equation}\label{ap:eq:psi-ineq}
 \psi(c)+\psi(d)\ge\psi\bigl(\sqrt{c^2+d^2}\bigr).
\end{equation}
\end{lemma}
\begin{proof}
Evenness follows from that of $\cosh$. Differentiation under the
expectation is valid because the first and second derivative integrands
are bounded in absolute value by $|\xi|$ and $\xi^2$, respectively.
The displayed second derivative is strictly positive.

For \eqref{ap:eq:psi-ineq}, define $F(x)=\log\cosh\sqrt{x}$ for $x\ge0$.
It is continuous at zero, with $F(0)=0$. For $x>0$, writing $r=\sqrt{x}$
gives
\[
 F''(x)=\frac{r\operatorname{sech}^2r-\tanh r}{4r^3}<0 .
\]
Indeed, $\tanh r-r\operatorname{sech}^2r$ vanishes at zero and has
derivative $2r\operatorname{sech}^2r\tanh r>0$ for $r>0$. Thus $F$ is
concave. For any $x,y\ge0$ with $x+y>0$, concavity and $F(0)=0$ imply
\[
 F(x)\ge\frac{x}{x+y}F(x+y),\qquad F(y)\ge\frac{y}{x+y}F(x+y).
\]
Adding these inequalities proves $F(x)+F(y)\ge F(x+y)$; the zero case is
immediate. Apply this pointwise to $x=c^2\xi^2$ and $y=d^2\xi^2$, and
then take expectations.
\end{proof}

\subsection{Proof of the cross-entropy separation}\label{app:ce-separation}
Retain the inputs and encoder family in \eqref{ap:eq:bottleneck}, but now let
$Y=(Y_1,Y_2)\in\mathcal Y:=\{-1,+1\}^2$. This pair indexes a single
four-class task. Conditional on the signals, its distribution is
\begin{equation}\label{ap:eq:posterior}
\begin{aligned}
 &\mathbb P(Y_1=a,Y_2=b\mid\xi_1,\xi_2)\\
 &\qquad=\frac{\exp(a\alpha_1\xi_1+b\alpha_2\xi_2)}
             {4\cosh(\alpha_1\xi_1)\cosh(\alpha_2\xi_2)},
             \qquad (a,b)\in\mathcal Y.
\end{aligned}
\end{equation}
Here $a,b$ are possible label-component values and
$\cosh r=(e^r+e^{-r})/2$. The loss is standard multiclass cross-entropy,
\[
 \ell(q,y)=-\log q_y,
\]
where $q=(q_y)_{y\in\mathcal Y}$ is a probability vector and $q_y$ is its
probability assigned to class $y$. Each private head is an arbitrary
bias-free linear softmax on its scalar input:
\begin{equation}\label{ap:eq:softmax-private}
\begin{aligned}
 q^\beta_{a,b}(z)&=\frac{\exp(\beta_{a,b}z)}
            {\sum_{(a',b')\in\mathcal Y}\exp(\beta_{a',b'}z)},\\
 \beta&=(\beta_{a,b})_{(a,b)\in\mathcal Y}\in\mathbb R^4.
\end{aligned}
\end{equation}
Thus $\mathcal H_i^{\mathrm{ind}}=\{q^\beta:\beta\in\mathbb R^4\}$; the four
coefficients are unrestricted and are not initially required to factor by
label component.

Assume the admissible shared-context family contains
$s_{\mathrm{ce}}^\star=(\theta_{h,\mathrm{ce}}^\star,0,0)$, whose four
output probabilities are
\begin{equation}\label{ap:eq:ce-head}
 [h_{\theta_{h,\mathrm{ce}}^\star}(z_1,z_2)]_{a,b}
  =\frac{\exp(a\alpha_1z_1+b\alpha_2z_2)}
               {4\cosh(\alpha_1 z_1)\cosh(\alpha_2 z_2)}.
\end{equation}
This is a standard four-class softmax with logits
$a\alpha_1z_1+b\alpha_2z_2$.

For a finite-valued random variable $C$ and any random variable $V$, write
$H(C\mid V)=\mathbb E[-\log\mathbb P(C\mid V)]$ for conditional entropy,
with the conditional probability evaluated at the realized $C$. Also write
$I(C;V)=H(C)-H(C\mid V)$ for mutual information. Define
\begin{equation}\label{ap:eq:ha}
 h_j=H(Y_j\mid\xi_j),\qquad a_j=\mathbb E\,\sigma(2\alpha_j|\xi_j|),
 \quad j=1,2,
\end{equation}
where $\sigma(r)=(1+e^{-r})^{-1}$ is the logistic function. Here
$h_j\in(0,\log2)$ is a conditional entropy and $a_j\in(1/2,1)$ is the
Bayes accuracy for predicting component $Y_j$ from $\xi_j$. For
independently optimal encoders, define the best four-class accuracy by
\begin{equation}\label{ap:eq:ind-accuracy}
 A_{\mathrm{ind}}=
 \sup_{\substack{\Theta\in\mathcal O_1\times\mathcal O_2\\
       g:\mathbb R^2\to\mathcal Y\text{ measurable}}}
       \mathbb P\{g(Z_\Theta)=Y\}.
\end{equation}

\paragraph{Strict separation in cross-entropy and accuracy.}
\bicomrestates{thm:softmax}{Information lost at standalone optima}
\emph{Under \eqref{ap:eq:bottleneck} and \eqref{ap:eq:posterior}--\eqref{ap:eq:ce-head},
the following statements hold.}
\begin{enumerate}
\item[(i)] \emph{The sets of independently optimal encoder parameters are exactly}
\begin{equation}\label{ap:eq:ce-opt}
\begin{aligned}
 \mathcal O_1 &=\mathbb R\setminus\{0\},\\
 \mathcal O_2 &=\{(\omega_1,0):\omega_1\ne0\}.
\end{aligned}
\end{equation}
\emph{Both standalone minimum cross-entropies equal $h_1+\log 2$. Every
encoder pair in these sets retains only $\xi_1$, and even an arbitrary
reoptimized fusion head has risk $R_{\mathrm{read}}(\Theta)=h_1+\log 2$.}
\item[(ii)] \emph{At the fixed context $s_{\mathrm{ce}}^\star$, the unique
conditional responses are $\Theta^\star=(1,(0,1))$. Their conditional values are}
\begin{equation}\label{ap:eq:ce-response}
 v_1(s_{\mathrm{ce}}^\star)=h_1+\log 2,\qquad
 v_2(s_{\mathrm{ce}}^\star)=h_2+\log 2.
\end{equation}
\emph{The fused output then equals the true posterior in
\eqref{ap:eq:posterior}. Consequently,}
\begin{equation}\label{ap:eq:ce-values}
\begin{aligned}
 R_{\mathrm{ind}}&= h_1+\log 2,\\
 R_{\mathrm{cond}}&= h_1+h_2=H(Y\mid X),\\
 R_{\mathrm{ind}}-R_{\mathrm{cond}}&=\log 2-h_2=I(Y_2;\xi_2)>0.
\end{aligned}
\end{equation}
\item[(iii)] \emph{The best accuracy after independent encoder optimization and
the accuracy of the conditional-response predictor satisfy}
\begin{equation}\label{ap:eq:ce-accuracy}
\begin{aligned}
 A_{\mathrm{ind}}&=\tfrac{a_1}{2}<a_1a_2\\
 &=\mathbb P\left\{\arg\max_{y\in\mathcal Y}
               [h_{\theta_{h,\mathrm{ce}}^\star}(\xi_1,\xi_2)]_y=Y\right\}.
\end{aligned}
\end{equation}
\emph{The quantity on the right is the unrestricted four-class Bayes
accuracy. Any fixed deterministic rule may be used to resolve ties.}
\end{enumerate}
The nontrivial part is that \emph{all} independently optimal second-modality
encoders discard $\xi_2$, even though \eqref{ap:eq:bottleneck} permits every
linear mixture of the two signals and \eqref{ap:eq:softmax-private} permits
every bias-free four-class linear head. The proof below establishes this
statement directly, rather than assuming that the encoder must select one
coordinate.

The mechanism is the same as for squared loss. Under the displayed shared
head, the second conditional path can change the prediction of $Y_2$, while
its missing first path contributes the constant $\log 2$. Matching the
conditional posterior of $Y_2$ therefore requires retaining $\xi_2$. The
entropy difference in \eqref{ap:eq:ce-values} is the information about $Y_2$ lost
by independently optimal representations, not an additional
information-theoretic training objective.

\begin{proof}[Proof of Theorem~\ref{thm:softmax}]
\bicomstep{Step 1: correlations and entropies.} The data model gives
\[
\begin{aligned}
 \mathbb E[Y_j\mid\xi_j]&=\tanh(\alpha_j\xi_j),\\
 \chi_j:=\mathbb E[\xi_jY_j]&=\psi'(\alpha_j),\qquad j=1,2.
\end{aligned}
\]
Here $\chi_j$ is the signal--label correlation for component $j$.
Lemma~\ref{ap:lem:psi} and $\alpha_1>\alpha_2>0$ imply $\chi_1>\chi_2>0$.
The variables $Y_1,Y_2$ are each marginally uniform, and their pairs
$(\xi_1,Y_1)$ and $(\xi_2,Y_2)$ are independent. Moreover,
\begin{equation}\label{ap:eq:entropy}
 h_j=\log 2+\psi(\alpha_j)-\alpha_j\chi_j .
\end{equation}
This follows by taking the expectation of the negative log conditional
probability of $Y_j$.

\bicomstep{Step 2: reduction of an arbitrary private head.}
Take a nonzero second-modality encoder. Its magnitude can be absorbed into
the unrestricted private-head coefficients, so normalize its output to
\[
 Z=r_1\xi_1+r_2\xi_2,\qquad
 r_j=\frac{\omega_j}{\sqrt{\omega_1^2+\omega_2^2}},\quad j=1,2 .
\]
Thus $r_1^2+r_2^2=1$ and $Z\sim\mathcal N(0,1)$. For a head coefficient
vector $\beta$, let $\mathcal L(\beta)=\mathbb E[-\log q^\beta_{Y_1,Y_2}(Z)]$.
The joint distribution of $(Z,Y_1,Y_2)$ is invariant under
$(Z,Y_1,Y_2)\mapsto(-Z,-Y_1,-Y_2)$. Therefore the transformed coefficients
$\beta'_{a,b}=-\beta_{-a,-b}$ have the same risk. Cross-entropy is convex
in the coefficient vector, so the average
$\bar\beta_{a,b}=(\beta_{a,b}-\beta_{-a,-b})/2$ satisfies
\[
 \mathcal L(\beta)\ge\mathcal L(\bar\beta).
\]
Every such average has the form $\bar\beta_{a,b}=ac+bd$ for some real
numbers $c,d$. Its four logits have normalizer $4\cosh(cZ)\cosh(dZ)$, and hence
\begin{equation}\label{ap:eq:risk-sym}
\begin{aligned}
 \mathcal L(\bar\beta)&=2\log 2+\psi(c)+\psi(d)\\
 &\quad-cr_1\chi_1-dr_2\chi_2 .
\end{aligned}
\end{equation}
The cross correlations $\mathbb E[\xi_2Y_1]$ and $\mathbb E[\xi_1Y_2]$
vanish by independence. This reduction is derived from the unrestricted
private-head class, not imposed on it in advance.

\bicomstep{Step 3: strict exclusion of every mixed encoder.}
Set $\upsilon=\sqrt{c^2+d^2}$ and
$\chi(r_1,r_2)=\sqrt{r_1^2\chi_1^2+r_2^2\chi_2^2}$. Lemma~\ref{ap:lem:psi}
and the Cauchy--Schwarz inequality give
\begin{equation}\label{ap:eq:risk-bound}
\begin{aligned}
 \mathcal L(\beta)&\ge 2\log 2+\psi(\upsilon)-\chi(r_1,r_2)\upsilon\\
 &\ge 2\log 2+\min_{\upsilon\ge0}\{\psi(\upsilon)-\chi(r_1,r_2)\upsilon\}.
\end{aligned}
\end{equation}
Since $\chi_2\le\chi(r_1,r_2)\le\chi_1$, strict convexity provides a
unique minimizer $\upsilon_r\in[\alpha_2,\alpha_1]$ characterized by
$\psi'(\upsilon_r)=\chi(r_1,r_2)$. If $r_2\ne0$, then
$\chi(r_1,r_2)<\chi_1$ and $\upsilon_r>0$, so
\[
\begin{aligned}
 &\psi(\upsilon_r)-\chi(r_1,r_2)\upsilon_r\\
 &\quad=\psi(\upsilon_r)-\chi_1\upsilon_r+
             [\chi_1-\chi(r_1,r_2)]\upsilon_r\\
 &\quad>\psi(\alpha_1)-\chi_1\alpha_1 .
\end{aligned}
\]
The last comparison also uses that $\alpha_1$ minimizes
$\psi(\upsilon)-\chi_1\upsilon$ on $[0,\infty)$. Thus every encoder with
$r_2\ne0$ has optimized private-head risk strictly greater than
\[
 2\log 2+\psi(\alpha_1)-\chi_1\alpha_1=h_1+\log 2 .
\]
This is a strict bound on the infimum over private heads, so it does not
require an unproved claim of private-head attainment for mixed encoders.
If $r_2=0$, the bound is attained by predicting $Y_1$ optimally from
$\xi_1$ and assigning probability $1/2$ to each value of $Y_2$. For the
unnormalized encoder $Z_2=\omega_1\xi_1$, use the finite coefficients
$\beta_{a,b}=a\alpha_1/\omega_1$. The zero encoder produces a uniform
four-class output with loss $2\log 2$, which is strictly worse. The same
conditional-entropy argument shows that the first modality is optimal
exactly when $\vartheta\ne0$. This proves \eqref{ap:eq:ce-opt} and the
standalone minimum values.

\bicomstep{Step 4: the best fusion head after independent optimization.}
At every independently optimal tuple, $Z_\Theta$ determines $\xi_1$ and
contains no information about $\xi_2$. The minimum expected log loss over
all measurable probability predictors is the conditional entropy of the
label given the available representations: subtracting that entropy from
any log loss gives an expected nonnegative KL divergence. Therefore
\[
 \begin{aligned}
 R_{\mathrm{read}}(\Theta)&=H(Y\mid\xi_1)\\
 &=H(Y_1\mid\xi_1)+H(Y_2)=h_1+\log 2 .
 \end{aligned}
\]
The optimum is attained by the true conditional posterior given $\xi_1$.

\bicomstep{Step 5: conditional responses and cross-entropy separation.}
At the displayed shared context, the conditional losses are
\begin{equation}\label{ap:eq:conditional-ce}
\begin{aligned}
 &L_1(\vartheta,s_{\mathrm{ce}}^\star)\\
 &\quad=\log 2+\mathbb E\bigl[\log(2\cosh(\alpha_1\vartheta\xi_1))
                         -Y_1\alpha_1\vartheta\xi_1\bigr],\\
 &L_2((\omega_1,\omega_2),s_{\mathrm{ce}}^\star)\\
 &\quad=\log 2+\mathbb E\bigl[\log(2\cosh(\alpha_2(\omega_1\xi_1+\omega_2\xi_2)))\\
 &\hspace{7em}-Y_2\alpha_2(\omega_1\xi_1+\omega_2\xi_2)\bigr].
\end{aligned}
\end{equation}
In each line, the excess of the binary cross-entropy term over $h_i$ is an
expected KL divergence from the true binary posterior. The excess vanishes
at $\vartheta=1$ in the first line and $(\omega_1,\omega_2)=(0,1)$ in
the second. Conversely, zero excess requires equality of the corresponding
posterior probabilities almost surely. Since the logistic function is
injective and the Gaussian input has nonsingular covariance, these
equalities require precisely those parameter values. This proves
uniqueness and \eqref{ap:eq:ce-response}.

At these responses the fused probabilities coincide with \eqref{ap:eq:posterior},
so the fused risk is $H(Y\mid X)=h_1+h_2$. This is a feasible value of
\eqref{ap:eq:cond}, and no predictor based on $X$ can have smaller
cross-entropy. Hence $R_{\mathrm{cond}}=h_1+h_2$. Since $Y_2$ is
marginally uniform and depends nontrivially on $\xi_2$,
$\log 2-h_2=I(Y_2;\xi_2)>0$. This proves \eqref{ap:eq:ce-values}.

\bicomstep{Step 6: classification accuracy.}
Given $\xi_j$, the more probable value of $Y_j$ has conditional probability
$\sigma(2\alpha_j|\xi_j|)$. A classifier that sees only $\xi_1$ must
guess the independent uniform component $Y_2$, so its optimal four-class
accuracy is $a_1/2$. With both signals, the maximum joint posterior is the
product of the two maximum component posteriors. Independence of
$\xi_1,\xi_2$ yields Bayes accuracy $a_1a_2$. Since $\alpha_2>0$ implies
$a_2>1/2$, the comparison is strict.
\end{proof}

\subsection{Proof of the general gap and error bounds}\label{app:product}
For the general result, let the class set be a finite Cartesian product
$\mathcal Y=\prod_{i=1}^m\mathcal Y_i$, where each component set
$\mathcal Y_i$ has at least two elements. A label is
$y=(y_1,\ldots,y_m)$. Fix a shared context $s$ and real-valued component
logit functions $\phi_{i,c}(z_i;\theta_h)$, one for each modality $i$ and
component class $c\in\mathcal Y_i$. Suppose the shared softmax has
additive component logits:
\begin{align}
 &[h_{\theta_h}(z_1,\ldots,z_m)]_y \notag\\
 &\qquad=\frac{\exp(\sum_i\phi_{i,y_i}(z_i;\theta_h))}
        {\sum_{\widetilde y\in\mathcal Y}
            \exp(\sum_i\phi_{i,\widetilde y_i}(z_i;\theta_h))} \notag\\
 &\qquad=\prod_{i=1}^{m}q_{i,s}(y_i\mid z_i), \label{ap:eq:product}\\
 &q_{i,s}(c\mid z_i)=\frac{\exp(\phi_{i,c}(z_i;\theta_h))}
          {\sum_{\widetilde c\in\mathcal Y_i}
                         \exp(\phi_{i,\widetilde c}(z_i;\theta_h))}.
 \label{ap:eq:factor}
\end{align}
Here $q_{i,s}$ is the component probability vector. The masks in
\eqref{eq:single} are any fixed $\zeta_i$, not necessarily zero. Assume
the conditional losses are finite on the admissible encoder domains and
their minima are attained.

Let $\pi(y\mid X)=\mathbb P(Y=y\mid X)$ be the true posterior, and let
\[
\begin{aligned}
 q_{s,\Theta}(y\mid X)&=[h_{\theta_h}(Z_\Theta)]_y,\\
 \widehat Y_{s,\Theta}(X)&=\arg\max_{y\in\mathcal Y}q_{s,\Theta}(y\mid X)
\end{aligned}
\]
be the predicted probability and its maximum-probability classifier. Ties
are resolved by a fixed rule. Define
\begin{align}
 R^{\mathrm{ce}}_{\mathrm{Bayes}}&=H(Y\mid X),\notag\\
 \Delta_{\mathrm{ce}}(s)&=R_{\mathrm{same}}(s)-R^{\mathrm{ce}}_{\mathrm{Bayes}}\ge0,\label{ap:eq:ce-bayes}\\
 \mathrm{Err}_{01}(s,\Theta)&=\mathbb P\{\widehat Y_{s,\Theta}(X)\ne Y\},\notag\\
 \mathrm{Err}_{01}^{\mathrm{Bayes}}&=1-\mathbb E\max_{y\in\mathcal Y}\pi(y\mid X).\label{ap:eq:err-bayes}
\end{align}
Thus $\Delta_{\mathrm{ce}}(s)$ is the cross-entropy approximation error
of the fixed head and encoder family, not an optimization gap. For
probability vectors $r,q$ on the same finite class set, write
$\mathrm{KL}(r\|q)=\sum_y r_y\log(r_y/q_y)$, with $0\log 0=0$.

\begin{theorem}[Cross-entropy and classification control under a product head]\label{thm:product}
\normalfont
\emph{Under \eqref{ap:eq:product}--\eqref{ap:eq:factor} and the preceding
finiteness and attainment assumptions, $R_{\mathrm{same}}(s)$ is
attained. For every admissible $\Theta$,}
\begin{align}
 &L_{\mathrm{fuse}}(s,\Theta)-R_{\mathrm{same}}(s)=\sum_{i=1}^m G_i(s,\Theta),
       \label{ap:eq:same-ce}\\
 &L_{\mathrm{fuse}}(s,\Theta)-H(Y\mid X)\notag\\
 &\qquad=\mathbb E\,\mathrm{KL}\bigl(\pi(\cdot\mid X)\|q_{s,\Theta}(\cdot\mid X)\bigr)\notag\\
 &\qquad=\sum_{i=1}^m G_i(s,\Theta)+\Delta_{\mathrm{ce}}(s),\label{ap:eq:excess-ce}\\
 &\mathrm{Err}_{01}(s,\Theta)-\mathrm{Err}_{01}^{\mathrm{Bayes}}\notag\\
 &\qquad\le\sqrt{2\left(\sum_{i=1}^m G_i(s,\Theta)+\Delta_{\mathrm{ce}}(s)\right)}.
 \label{eq:ce-error}
\end{align}
\emph{If there is an admissible encoder tuple $\Theta^\dagger$ satisfying
$q_{s,\Theta^\dagger}(\cdot\mid X)=\pi(\cdot\mid X)$ almost surely, then
$\Delta_{\mathrm{ce}}(s)=0$. In that case, conditional gaps
$G_i(s,\Theta)\le\varepsilon_i$, with $\varepsilon_i\ge0$, imply excess
Bayes cross-entropy at most $\sum_i\varepsilon_i$ and excess classification
error at most $\sqrt{2\sum_i\varepsilon_i}$.}
\end{theorem}

The same-head identity does not assume conditional independence of the
true label components. Such independence, in a realizable form compatible
with the encoders, is relevant to making the approximation term zero.
Without posterior realizability, vanishing conditional gaps certify
optimality within the fixed head, not Bayes optimality.

For the four-class construction, \eqref{ap:eq:ce-head} is a special case of
\eqref{ap:eq:product}, and Theorem~\ref{thm:softmax} provides a
posterior-realizing conditional response. Therefore, for every encoder
tuple in \eqref{ap:eq:bottleneck},
\begin{align}
 &L_{\mathrm{fuse}}(s_{\mathrm{ce}}^\star,\Theta)-(h_1+h_2)\notag\\
 &\qquad=G_1(s_{\mathrm{ce}}^\star,\Theta)+G_2(s_{\mathrm{ce}}^\star,\Theta),
 \label{ap:eq:example-ce}\\
 &\mathrm{Err}_{01}(s_{\mathrm{ce}}^\star,\Theta)-(1-a_1a_2)\notag\\
 &\qquad\le\sqrt{2\bigl(G_1(s_{\mathrm{ce}}^\star,\Theta)+G_2(s_{\mathrm{ce}}^\star,\Theta)\bigr)} .
 \label{ap:eq:example-err}
\end{align}
The proof below establishes these identities and inequalities, including
the finite-class probability bound.

\begin{proof}[Proof of Theorem~\ref{thm:product}]
\bicomstep{Step 1: the same-head risk identity.}
The finite Cartesian-product sum in \eqref{ap:eq:product} factors as
\[
 \sum_{y\in\mathcal Y}\exp\left(\sum_i\phi_{i,y_i}(z_i;\theta_h)\right)
 =\prod_{i=1}^m\sum_{c\in\mathcal Y_i}\exp(\phi_{i,c}(z_i;\theta_h)).
\]
Thus the fused log loss is the sum of component log losses. Define the
expected component loss and the mask-only constant by
\[
\begin{aligned}
 E_i(\theta_i,s)&=\mathbb E[-\log q_{i,s}(Y_i\mid f_i(X_i;\theta_i))],\\
 M_i(s)&=\mathbb E[-\log q_{i,s}(Y_i\mid\zeta_i)].
\end{aligned}
\]
Here $E_i$ depends on the target encoder, whereas $M_i(s)$ does not
depend on any encoder parameter at the fixed context. Therefore
\[
\begin{aligned}
 L_{\mathrm{fuse}}(s,\Theta)&=\sum_iE_i(\theta_i,s),\\
 L_i(\theta_i,s)&=E_i(\theta_i,s)+\sum_{j\ne i}M_j(s),\\
 G_i(s,\Theta)&=E_i(\theta_i,s)-\min_{u_i\in\mathcal D_i}E_i(u_i,s).
\end{aligned}
\]
The product encoder domain and lower-level attainment imply
\[
 R_{\mathrm{same}}(s)=\sum_i\min_{u_i\in\mathcal D_i}E_i(u_i,s),
\]
and the minimizing component encoders jointly attain this value.
Subtraction gives \eqref{ap:eq:same-ce}. No independence assumption on the
data distribution has been used.

\bicomstep{Step 2: the Bayes cross-entropy decomposition.}
Conditioning on $X$ and subtracting the entropy gives
\[
\begin{aligned}
 &L_{\mathrm{fuse}}(s,\Theta)-H(Y\mid X)\\
 &\quad=\mathbb E\sum_{y\in\mathcal Y}\pi(y\mid X)
                \log\frac{\pi(y\mid X)}{q_{s,\Theta}(y\mid X)}\\
 &\quad=\mathbb E\,\mathrm{KL}\bigl(\pi(\cdot\mid X)\|q_{s,\Theta}(\cdot\mid X)\bigr).
\end{aligned}
\]
This proves nonnegativity of the approximation error and, together with
Step 1, gives \eqref{ap:eq:excess-ce}. If an admissible tuple realizes
the posterior, its expected KL divergence is zero. It therefore attains
Bayes cross-entropy and makes $\Delta_{\mathrm{ce}}(s)=0$.

\bicomstep{Step 3: a finite-class probability inequality.}
For probability vectors $r,q$ on a finite set, with $q$ strictly positive,
let $D=\{y:r_y\ge q_y\}$, and set $r_D=\sum_{y\in D}r_y$,
$q_D=\sum_{y\in D}q_y$. Then $r_D-q_D=\tfrac12\|r-q\|_1$, where
$\|r-q\|_1=\sum_y|r_y-q_y|$ is the $\ell_1$ distance. Grouping the
classes in $D$ and its complement and applying the log-sum inequality gives
\[
 \mathrm{KL}(r\|q)\ge r_D\log\frac{r_D}{q_D}
           +(1-r_D)\log\frac{1-r_D}{1-q_D}.
\]
For fixed $q_D\in(0,1)$, the binary divergence on the right, as a
function of $r_D$, has value and first derivative zero at $r_D=q_D$
and second derivative $1/[r_D(1-r_D)]\ge4$. Hence it is at least
$2(r_D-q_D)^2$. The cases of equal vectors or boundary values follow
directly or by continuity. Consequently,
\begin{equation}\label{ap:eq:pinsker}
 \|r-q\|_1\le\sqrt{2\,\mathrm{KL}(r\|q)} .
\end{equation}
For completeness, the log-sum inequality used here follows by writing, on
each group, the ungrouped log sum minus the grouped log sum as the group's
total $r$-mass times a nonnegative KL divergence. Nonnegativity follows
from $\log x\le x-1$.

\bicomstep{Step 4: from cross-entropy to classification error.}
Fix an input value $x$, set $r=\pi(\cdot\mid x)$ and $q=q_{s,\Theta}(\cdot\mid x)$,
and choose $y^\star\in\arg\max_y r_y$ and $\widehat y\in\arg\max_y q_y$
according to the fixed tie rule. If they differ,
$q_{\widehat y}\ge q_{y^\star}$ implies
\[
\begin{aligned}
 r_{y^\star}-r_{\widehat y}
 &\le (r_{y^\star}-q_{y^\star})+(q_{\widehat y}-r_{\widehat y})\\
 &\le\|r-q\|_1\le\sqrt{2\,\mathrm{KL}(r\|q)} .
\end{aligned}
\]
If the labels agree, the conditional excess classification error is zero
and the same bound holds. Taking expectations and using concavity of the
square root gives
\[
\begin{aligned}
 &\mathrm{Err}_{01}(s,\Theta)-\mathrm{Err}_{01}^{\mathrm{Bayes}}\\
 &\qquad\le\sqrt{2\,\mathbb E\,\mathrm{KL}
                   \bigl(\pi(\cdot\mid X)\|q_{s,\Theta}(\cdot\mid X)\bigr)} .
\end{aligned}
\]
Substitute \eqref{ap:eq:excess-ce} to obtain \eqref{eq:ce-error}. The
stated approximate-response guarantees follow by replacing each gap by
its upper bound $\varepsilon_i$.
\end{proof}

\subsection{Response-distance estimate for penalty feasibility}\label{app:response-distance}
The following regularity assumption is used only for the penalty analysis;
it is not required by the prediction-risk identities or asserted for the
neural encoders.

\begin{assumption}[Regular shared-context responses]\label{ass:regular-response}
For each fixed $s$, every $L_i(\cdot,s)$ is $\mu$-strongly convex with a
unique minimizer $b_i(s)$, for a common $\mu>0$.
\end{assumption}
Set $\Theta^*(s)=(b_i(s))_{i=1}^m$, $Q(w)=\sum_iG_i(w)^2$, and
$C_0=\sqrt{2/\mu}\,m^{1/4}$, where $w=(s,\Theta)$.

The estimate below relates the squared penalty in Section~\ref{sec:method}
to the parameter distance used in Appendix~\ref{app:penalty}.

\begin{lemma}[Gap-to-response control]\label{lem:gap-response}
Under Assumption~\ref{ass:regular-response}, with $\Theta^*(s)$, $Q$,
and $C_0$ as defined above,
\begin{equation}\label{ap:eq:distance}
 \|\Theta-\Theta^*(s)\|
 \le\sqrt{\frac2\mu\sum_iG_i(w)}\le C_0 Q(w)^{1/4}.
\end{equation}
\end{lemma}
\begin{proof}[Proof of Lemma~\ref{lem:gap-response}]
Strong convexity at a minimizing response gives
\[
 G_i(w)\ge\tfrac{\mu}{2}\|\theta_i-b_i(s)\|^2 .
\]
Sum over modalities and take square roots. Then apply
$\sum_iG_i\le\sqrt m\,(\sum_iG_i^2)^{1/2}=\sqrt m\,Q^{1/2}$
to obtain the second inequality in \eqref{ap:eq:distance}.
\end{proof}

\subsection{Penalty structure, feasibility, and sharpness}\label{app:penalty}
\begin{proposition}[Reduction to auxiliary supervision]\label{prop:aux-supervision}
If every $L_i$ depends only on its encoder, then $v_i=\min_uL_i(u)$ is
constant and
\begin{equation}\label{ap:eq:flat}
 \Phi_{\rho,1}=L_{\mathrm{fuse}}+\sum_i\rho_iL_i(\theta_i)-\sum_i\rho_i v_i.
\end{equation}
The linear-gap objective has the gradients and minimizers of flat multi-loss
training; the squared penalty contributes $2\rho_i(L_i-v_i)\nabla L_i$.
\end{proposition}
\begin{proof}[Proof of Proposition~\ref{prop:aux-supervision}]
When each lower loss has no context dependence, $v_i=\min_u L_i(u)$ is
constant. Expanding $\sum_i\rho_i(L_i-v_i)$ gives \eqref{ap:eq:flat},
whose last term affects neither gradients nor minimizers. Differentiating
$\rho_i(L_i-v_i)^2$ gives $2\rho_i(L_i-v_i)\nabla L_i$.
\end{proof}

\begin{theorem}[Sharp squared-penalty feasibility]\label{thm:penalty}
Under Assumption~\ref{ass:regular-response}, let
$w_\rho=(s_\rho,\Theta_\rho)$ globally minimize $L_{\mathrm{fuse}}+\rho Q$
for $\rho>0$. Suppose its same-context response
$(s_\rho,\Theta^*(s_\rho))$ is admissible and
$|L_{\mathrm{fuse}}(s,\Theta)-L_{\mathrm{fuse}}(s,\Theta^*(s))|
\le L_f\|\Theta-\Theta^*(s)\|$ on the comparison region. Then
\begin{align}
 Q(w_\rho)&\le (L_f C_0/\rho)^{4/3},\notag\\
 \max_i G_i(w_\rho)&\le (L_f C_0/\rho)^{2/3},\label{ap:eq:penalty-gap}\\
 \|\Theta_\rho-\Theta^*(s_\rho)\|&\le C_0(L_f C_0/\rho)^{1/3}.
 \label{ap:eq:penalty-distance}
\end{align}
The individual-gap and distance exponents are sharp over this class.
\end{theorem}

Here $L_f$ bounds variation of the fused loss on the stated comparison
region. The theorem concerns global penalized solutions, not
training-iteration complexity or prediction accuracy.

\begin{proof}[Proof of Theorem~\ref{thm:penalty}]
Let $\bar w_\rho=(s_\rho,\Theta^*(s_\rho))$. The gaps vanish at this
admissible same-context response. Global optimality yields
\[
\begin{aligned}
 \rho Q(w_\rho)&\le L_{\mathrm{fuse}}(\bar w_\rho)-L_{\mathrm{fuse}}(w_\rho)\\
 &\le L_f\|\Theta_\rho-\Theta^*(s_\rho)\|\le L_f C_0 Q(w_\rho)^{1/4}.
\end{aligned}
\]
If $Q=0$, all claims hold. Otherwise divide by $Q^{1/4}$ to obtain
$Q\le(L_f C_0/\rho)^{4/3}$. Each $G_i\le\sqrt Q$ gives the gap bound, and
substitution into Lemma~\ref{lem:gap-response} gives the distance bound.
\end{proof}

\paragraph{Approximate global solutions.}
For a $\delta$-global penalty minimizer, the comparison instead gives
$\rho Q\le L_f C_0 Q^{1/4}+\delta$. Consequently,
\begin{equation}\label{ap:eq:approx-global}
 Q(w_\rho)\le\max\{(2L_f C_0/\rho)^{4/3},\,2\delta/\rho\}.
\end{equation}
If $Q$ exceeded both terms, each right-hand term in the preceding
comparison would be smaller than $\rho Q/2$, a contradiction.

\paragraph{A matching example.}
Take one scalar encoder, upper domain $\theta\in[0,1]$, lower loss
$L(u)=u^2/2$, and fused loss $L_{\mathrm{fuse}}(\theta)=(\theta-1)^2/2$.
The conditional optimum is zero, $\mu=1$, and the fused loss is
1-Lipschitz on the upper domain. The penalized problem is
\[
 \min_{\theta\in[0,1]}\ \frac12(\theta-1)^2+\frac{\rho}{4}\theta^4.
\]
For $\rho>0$, its unique minimizer lies in $(0,1)$ and satisfies
$\theta_\rho-1+\rho\theta_\rho^3=0$. Hence $\theta_\rho\to0$ and
$\rho^{1/3}\theta_\rho\to1$, giving
\[
 \rho^{2/3}G(\theta_\rho)\longrightarrow\tfrac12,\qquad
 \rho^{1/3}|\theta_\rho|\longrightarrow1 .
\]
The gap and distance exponents are attained. This example also shows that
a finite squared penalty need not enforce exact feasibility. For
comparison, an arbitrary feasible point $w^\dagger$ and lower bound
$L_{\mathrm{fuse}}\ge f_{\inf}$ give only
$\rho Q(w_\rho)\le L_{\mathrm{fuse}}(w^\dagger)-f_{\inf}$, or an
$O(\rho^{-1/2})$ individual-gap bound. The sharper exponent uses the
same-context comparison.
\subsection{Auxiliary representation and value derivatives}
\label{app:auxiliary}

Write $w=(s,\Theta)$, $U=(u_1,\ldots,u_m)\in\mathcal D$, and
$[z]_+=\max\{z,0\}$. For the representation below, define the penalty
in \eqref{eq:penalty} by the same expression for any $p\ge1$.

\begin{proposition}[Auxiliary representation]\label{prop:aux}
For fixed $w$, nonnegative $\rho_i$, $p\ge1$, and attained lower-level minima,
\begin{equation}
\begin{aligned}
 \Phi_{\rho,p}(w)
 &= L_{\mathrm{fuse}}(w) + \max_{U\in\mathcal D}
       \sum_i \rho_i [D_i(w,u_i)]_+^p,\\
 D_i(w,u_i)&=L_i(\theta_i,s)-L_i(u_i,s).
\end{aligned}
\label{eq:aux}
\end{equation}
For $p=1$, the positive part may be omitted from this maximization identity.
For $p=2$, replacing the positive-part square with an unrestricted square is
not equivalent in general.
\end{proposition}

\begin{proof}[Proof of Proposition~\ref{prop:aux}]
For fixed $w=(s,\Theta)$, every admissible response satisfies
\[
 L_i(\theta_i,s)-L_i(u_i,s)
 \le L_i(\theta_i,s)-v_i(s)=G_i(w).
\]
Since $G_i\ge 0$ and $x\mapsto[x]_+^p$ is nondecreasing for $p\ge1$,
each term on the right of \eqref{eq:aux} is at most $\rho_i G_i^p$.
Choosing a minimizing response for each modality attains equality.
These choices can be made independently after $s$ is fixed.
For $p=1$, the same upper bound and attaining response hold without
the positive part. For $p=2$, consider $L(u)=u^2$ and current
$\theta=0$. The exact squared gap is zero, whereas
$\sup_u (0-u^2)^2=\infty$. Thus an unrestricted squared difference
does not give the desired value identity.
\end{proof}

\paragraph{Differentiating the conditional value.}
A sufficient differentiable-envelope setting is locally uniform strong
convexity in the response argument, a unique minimizing response,
continuously differentiable losses, and suitable local boundedness of
the response. Then
\[
 \nabla_s v_i(s)=\partial_s L_i(b_i(s),s).
\]
The response argument is held fixed on the right. With
$A_i(w)=L_i(\theta_i,s)$ and $B_i(w,u)=L_i(u,s)$,
\[
 \nabla G_i(w)=\nabla A_i(w)-\partial_w B_i(w,b_i(s)),
\]
which gives \eqref{eq:envelope} on the shared-context block. Holding
auxiliary parameters fixed in the outer step therefore preserves
explicit head and mask derivatives. If responses are nonunique, a value
function may be nondifferentiable; choosing an arbitrary response does
not automatically define its gradient.

\subsection{Finite-response technical results}
\label{app:finite-response}

These results quantify approximation of the mathematical reference, not
an empirical modality-capacity ranking. For a fixed objective and
context, write
\[
\begin{aligned}
 D_i &= L_i(\theta_i,s)-L_i(u_i,s),\\
 e_i &= L_i(u_i,s)-v_i(s),\qquad G_i=D_i+e_i.
\end{aligned}
\]
Here $e_i\ge0$; if the response is non-worsening on this same
objective, $0\le D_i\le G_i$.

\begin{lemma}[Finite-step response error]\label{lem:finite-response}
Let $L_i(\cdot,s)$ be $\mu_i$-strongly convex and $\Lambda_i$-smooth
on $\mathbb{R}^{d_i}$. Starting at $u_i^0=\theta_i$, take $T$
deterministic gradient steps with $0<\eta_i\le1/\Lambda_i$. For the
last iterate, or the best iterate on that objective,
\[
\begin{aligned}
 e_i^T &\le (1-\mu_i\eta_i)^T G_i,\\
 [1-(1-\mu_i\eta_i)^T]G_i &\le D_i^T\le G_i .
\end{aligned}
\]
\end{lemma}

\begin{proof}
Smoothness implies
$L_i(u_i^{t+1},s)\le L_i(u_i^t,s)-\frac{\eta_i}{2}\|\nabla L_i(u_i^t,s)\|^2$.
Strong convexity gives $\|\nabla L_i(u_i^t,s)\|^2\ge2\mu_i e_i^t$.
Thus $e_i^{t+1}\le(1-\mu_i\eta_i)e_i^t$, with $e_i^0=G_i$. Iterate
and use $D_i^T=G_i-e_i^T$. Selecting the best iterate on the same
objective cannot increase the residual.
\end{proof}

Without convexity, $\Lambda_i$-smoothness alone gives, for
$g_i=\nabla L_i(\theta_i,s)$,
\[
\begin{aligned}
 &\eta_i(1-\Lambda_i\eta_i/2)\|g_i\|^2\\
 &\quad\le L_i(\theta_i,s)-L_i(\theta_i-\eta_i g_i,s)\\
 &\quad\le \eta_i(1+\Lambda_i\eta_i/2)\|g_i\|^2.
\end{aligned}
\]
This follows from the two-sided smoothness inequality. It concerns one
loss decrease, not the gradient of a different regularizer.

Set $\widetilde g_i=\nabla A_i-\partial_w B_i(w,u_i)$ and
$d=\nabla L_{\mathrm{fuse}}+2\sum_i\rho_iD_i\widetilde g_i$.

\begin{proposition}[Finite-response gradient error]\label{prop:finite-gradient}
Assume the differentiable-envelope setting above, $\mu_i$-strong
convexity in the response, $G_i\le\overline G_i$,
$\|\widetilde g_i\|\le H_i$, and $C_i$-Lipschitz dependence of
$\partial_w B_i(w,u)$ on $u$. Then
\[
 \|d-\nabla\Phi_{\rho,2}\|
 \le 2\sum_i\rho_i\bigl(H_i e_i+\overline G_i C_i\sqrt{2e_i/\mu_i}\bigr).
\]
\end{proposition}

\begin{proof}
For $g_i^*=\nabla A_i-\partial_w B_i(w,b_i(s))$, strong convexity and
Lipschitz continuity give $\|u_i-b_i(s)\|\le\sqrt{2e_i/\mu_i}$ and
$\|\widetilde g_i-g_i^*\|\le C_i\sqrt{2e_i/\mu_i}$. Now
$D_i\widetilde g_i-G_i g_i^*=-e_i\widetilde g_i+G_i(\widetilde g_i-g_i^*)$.
Take norms, use the bounds, multiply by $2\rho_i$, and sum; the fused
gradients cancel.
\end{proof}

These fixed-objective statements do not establish their assumptions for
changing minibatches, momentum, or arbitrary adaptive response
selection. They are not required to interpret the validation curves as
predictive observations.

\section{Additional experimental comparisons}\label{app:benchmark}\label{app:experiments}

\paragraph{Common feature readout.}
After checkpoint selection, we freeze the encoders and extract each input's
512-dimensional feature before fusion. We fit a separate multinomial logistic
classifier with an intercept to the unscaled training features for each
modality and seed. We use an $L_2$ penalty and L-BFGS with tolerance $10^{-4}$.
Validation macro-F1 selects $C\in\{0.01,0.1,1,10\}$, breaking ties in favor of
the smaller $C$. We evaluate the selected classifier on the test split.

\paragraph{Prediction through the trained model.}
For the native single-input comparisons below, MIMO uses the trained auxiliary head for the
available modality. BiCOM uses its shared fusion head and the learned
placeholder for the absent modality. For each seed $s$ we compute
$w_s=\min\{F_{1,s}^{\mathrm{audio}},F_{1,s}^{\mathrm{visual}}\}$.
The lower-scoring input can differ between seeds and methods.

\paragraph{MIMO implementation and coefficient controls.}
The MIMO row in the main benchmark uses the original implementation.
Two controls rerun the MIMO objective in BiCOM's training program. The first
uses the standard MIMO coefficients. The second selects coefficients on
validation data. The two choices yield identical checkpoints on CREMA-D and
different checkpoints on Kinetics-Sounds. Table~\ref{tab:mimo-controls}
reports each run under its own trained prediction heads.

\begin{table}[!htbp]
\centering
\caption{\textbf{MIMO implementation and coefficient controls.} Test
macro-F1 (\%), mean $\pm$ sample SD over five seeds. The controls use a
common training program with standard or validation-selected coefficients.
Weaker denotes the lower trained single-input score within each seed.}
\label{tab:mimo-controls}
\small
\setlength{\tabcolsep}{2.2pt}
\begin{tabular*}{\linewidth}{@{\extracolsep{\fill}}lccc@{}}
\toprule
Method & Fused & Video only & Weaker \\
\midrule
\multicolumn{4}{@{}l}{\textit{CREMA-D}} \\
MIMO & $77.27\pm1.55$ & $55.87\pm4.51$ & $53.70\pm1.95$ \\
Standard control & $76.97\pm0.84$ & $56.24\pm3.61$ & $54.23\pm2.10$ \\
Reselected control & $76.97\pm0.84$ & $56.24\pm3.61$ & $54.23\pm2.10$ \\
BiCOM & $\mathbf{78.41}\pm1.37$ & $\mathbf{65.85}\pm1.47$ & $\mathbf{60.31}\pm1.35$ \\
\midrule
\multicolumn{4}{@{}l}{\textit{Kinetics-Sounds}} \\
MIMO & $\mathbf{63.10}\pm0.93$ & $47.37\pm2.86$ & $\mathbf{40.63}\pm1.68$ \\
Standard control & $62.61\pm1.05$ & $\mathbf{48.41}\pm2.27$ & $38.98\pm2.40$ \\
Reselected control & $61.68\pm1.79$ & $40.64\pm1.75$ & $40.24\pm1.28$ \\
BiCOM & $62.42\pm1.03$ & $39.83\pm2.41$ & $38.75\pm1.02$ \\
\bottomrule
\end{tabular*}
\end{table}

Against the control with validation-selected coefficients, BiCOM's fused
macro-F1 is higher by 1.44 points on CREMA-D (paired 95\% CI
[$-0.05$, 2.92]) and 0.75 on Kinetics-Sounds ([$-2.20$, 3.69]).
On Kinetics-Sounds, the control with standard coefficients reaches 62.61
and BiCOM reaches 62.42. Table~\ref{tab:single} gives the single-input
comparisons under both coefficient choices.

\begin{table}[!htbp]
\centering
\caption{\textbf{Single-input prediction relative to the MIMO controls.}
Values are five-seed paired differences in test macro-F1 points,
BiCOM minus control. The standard and reselected coefficients yield
identical checkpoints on CREMA-D. Weaker denotes the lower modality
score within a seed and readout.}
\label{tab:single}
\small
\setlength{\tabcolsep}{3pt}
\begin{tabular*}{\linewidth}{@{\extracolsep{\fill}}lccc@{}}
\toprule
& CREMA-D & \multicolumn{2}{c}{Kinetics-Sounds} \\
\cmidrule(lr){2-2}\cmidrule(l){3-4}
Readout & Both & Standard & Reselected \\
\midrule
\multicolumn{4}{@{}l}{\textit{Frozen linear probe}} \\
Audio & $+2.20$ & $+2.63$ & $-2.02$ \\
Visual & $+4.90$ & $-2.59$ & $-0.11$ \\
Weaker & $+2.20$ & $+2.63$ & $-2.02$ \\
\midrule
\multicolumn{4}{@{}l}{\textit{Trained single-input head}} \\
Audio & $+5.35$ & $+1.46$ & $-1.34$ \\
Visual & $+9.61$ & $-8.59$ & $-0.81$ \\
Weaker & $+6.08$ & $-0.22$ & $-1.49$ \\
\bottomrule
\end{tabular*}
\end{table}

\paragraph{Paired seed differences.}
Table~\ref{tab:crema-paired-readouts} gives the weaker-input scores behind
the paired CREMA-D comparison. BiCOM improves on the standard-coefficient
control in all five seeds, by 6.08 points on average (95\% CI
[2.48, 9.68], Holm-adjusted $p=0.0187$). For Kinetics-Sounds the
corresponding difference is $-0.22$ points (95\% CI [$-3.26$, 2.81]).
Intervals use the five within-seed differences and a $t$ distribution with
four degrees of freedom. Within each dataset, Holm adjustment covers two
comparisons of the lower-scoring modality against the standard-coefficient
control, one using the linear probe and one using the trained prediction
head. These intervals describe variation across training runs on a fixed split.

\begin{table}[!htbp]
\centering
\caption{Weaker-input macro-F1 (\%) on the 744 CREMA-D test clips. The
control uses MIMO with standard coefficients in BiCOM's training program.}
\label{tab:crema-paired-readouts}
\small
\begin{tabular}{@{}rrr@{}}
\toprule
Seed & Control & BiCOM \\
\midrule
999  & 57.36 & 59.91 \\
1000 & 55.00 & 59.28 \\
1001 & 53.96 & 59.65 \\
1002 & 52.91 & 62.66 \\
1003 & 51.91 & 60.05 \\
\midrule
Mean & 54.23 & 60.31 \\
\bottomrule
\end{tabular}
\end{table}

\paragraph{Complete-input benchmark tests.}
For Table~\ref{tab:benchmark}, we compare BiCOM with each of the seven baselines
using two-sided tests and apply the Holm correction within each dataset. On
CREMA-D, the paired tests favor BiCOM over OGM-GE and MLA at the 0.05 level.
On Kinetics-Sounds, post hoc Welch tests using the updated five-run means and
sample SDs favor BiCOM over Joint, OGM-GE, MLA and MLGM at that level. The
comparisons with the top-scoring method on each dataset do not meet that
threshold. The two-dataset average is descriptive.

\subsection{Exploratory comparisons on seven tasks}\label{app:exploratory}

Table~\ref{tab:exploratory} reports the earlier seven-task comparison between
joint and bilevel training. The experiment recorded a pair of checkpoint scores
per task without seed-level dispersion. The CREMA-D split here has 669 test
clips, compared with 744 in the five-seed benchmark. Model selection for
AV-MNIST is undocumented for these checkpoints. These scores describe the
reported runs and are excluded from the two-dataset mean in
Table~\ref{tab:benchmark}.

\begin{table}[!htbp]
\centering
\caption{\textbf{Earlier checkpoint comparisons.} Fused test macro-F1 (\%).
Differences in percentage points use unrounded scores.}
\label{tab:exploratory}
\small
\setlength{\tabcolsep}{3pt}
\begin{tabular*}{\columnwidth}{@{\extracolsep{\fill}}lrrr@{}}
\toprule
Dataset & Joint & Bilevel & Difference \\
\midrule
AV-MNIST & 72.03 & 72.60 & $+0.58$ \\
CREMA-D & 56.08 & 68.77 & $+12.69$ \\
UR-Funny & 62.73 & 65.03 & $+2.29$ \\
CMU-MOSEI & 37.64 & 37.36 & $-0.28$ \\
CMU-MOSI & 71.94 & 72.46 & $+0.52$ \\
Kinetics-Sounds & 47.55 & 55.33 & $+7.78$ \\
RAVDESS & 61.03 & 55.02 & $-6.02$ \\
\bottomrule
\end{tabular*}
\end{table}

For UR-Funny, single-input macro-F1 changes from 45.35 to 57.85 for audio,
from 53.23 to 57.63 for video, and from 59.73 to 61.91 for text. The
12.51-point audio difference and the 2.29-point fusion difference are
computed before rounding.

\section{Correctness sets for individual inputs}\label{app:readouts}
\label{app:correct}

\paragraph{CREMA-D case study.}
For a given seed, let $A$ be the clips classified correctly from audio alone
and $V$ those classified correctly from video alone. The four counts in
Table~\ref{tab:correctness-counts} partition the same 744 test clips. A clip
in the intersection receives the correct emotion label from either stream
on its own. The table gives the mean and sample standard deviation of each
count across training seeds. Figure~\ref{fig:intro-crema-overlap} displays the mean
counts as areas. Identifying which specific clips changed status between
methods would require matching their per-clip predictions.

\begin{table}[!htbp]
\centering
\caption{CREMA-D test clips by correctness of the audio and video
single-input predictions (mean $\pm$ sample SD, five seeds). Each model
uses its own fusion head. MIMO uses the same checkpoints as the main benchmark.}
\label{tab:correctness-counts}
\small
\setlength{\tabcolsep}{2.5pt}
\begin{tabular}{@{}lrrr@{}}
\toprule
Correct from & Joint & MIMO & BiCOM \\
\midrule
Audio only & $228.8\pm13.0$ & $199.6\pm19.4$ & $150.2\pm4.2$ \\
Both separately & $165.8\pm23.9$ & $200.4\pm18.1$ & $296.6\pm10.1$ \\
Video only & $197.6\pm17.6$ & $212.4\pm14.2$ & $191.4\pm18.3$ \\
Neither & $151.8\pm9.6$ & $131.6\pm9.4$ & $105.8\pm9.6$ \\
\bottomrule
\end{tabular}
\end{table}

For this figure, the absent feature is replaced by the training-set mean
for Joint and MIMO, and by the learned placeholder for BiCOM.
For the trained single-input predictions in Appendix~\ref{app:benchmark},
MIMO uses its modality-specific auxiliary heads.

\begin{figure}[!htbp]
\centering
\includegraphics[width=\linewidth]{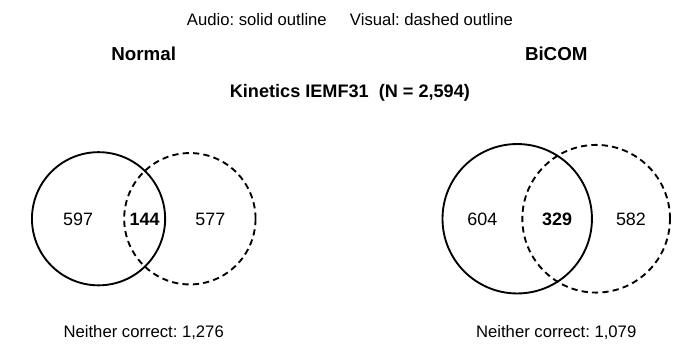}
\caption{Single-input correctness sets on Kinetics IEMF31. Normal denotes
joint training. Circle areas and their intersection use a common scale. Each
panel gives counts from one checkpoint on the same test clips.}
\label{fig:kinetics-correctness}
\end{figure}

\paragraph{An earlier Kinetics example.}
Figure~\ref{fig:kinetics-correctness} shows one selected checkpoint per
method on the 2,594 Kinetics IEMF31 test clips. Under Joint, 597 clips were
correct from audio only, 144 from both inputs separately, and 577 from video
only. The corresponding BiCOM counts were 604, 329, and 582. Both branches
missed 1,276 clips under Joint and 1,079 under BiCOM. Both single-input
accuracies therefore rose in this pair. Across five seeds, Table~\ref{tab:mimo-controls} shows that
MIMO's trained heads score higher than BiCOM on video alone and on the weaker input
on Kinetics-Sounds.

\section{Fixed-head measurements and reference ablations}\label{app:continuation}

\subsection{Common-budget encoder refit}\label{sec:refitting}
We separately refit the audio and visual encoders for all
eight methods under the same training budget. Each run uses a copy of one original encoder with its
own fusion head, the remaining parameters and the missing-modality feature
held fixed. A common stratified tenth of the original training split is
reserved for evaluating cross-entropy. The update/holdout sample counts
are 5,425/603 for CREMA-D and 11,965/1,330 for Kinetics-Sounds.

For each learning rate ($10^{-4},3\times10^{-4},10^{-3}$), we start from the
same encoder and use SGD for two epochs with the same batch order, batch size
32, zero momentum and zero weight decay. Batch-normalization statistics in the
copied encoder update during training and are fixed during evaluation.
Candidate checkpoints include the starting encoder, every 100th update and
the final iterate. The loss reduction is the starting holdout cross-entropy
minus the lowest holdout cross-entropy among these candidates. The
holdout examples were available during the original multimodal training.

Table~\ref{tab:refit} shows the smallest absolute reduction for BiCOM in all
four dataset--modality comparisons. The initial loss affects this comparison.
On CREMA-D vision, Joint starts at 1.0663 and BiCOM at 0.0609. Relative to
the starting loss within each seed, their mean reductions are 19.96\% and
19.08\%. BiCOM has the smallest relative reduction in three of four
comparisons. MLGM has the smallest on CREMA-D vision.

\begin{table}[!htbp]
\centering
\caption{\textbf{Loss reduction found by refitting a single encoder.}
Holdout cross-entropy reduction under each model's fixed fusion head
using a common budget (five-seed mean $\pm$ sample SD).
The Kinetics-Sounds runs predate the updated complete-input benchmark.}
\label{tab:refit}
\small
\setlength{\tabcolsep}{3pt}
\begin{tabular*}{\linewidth}{@{\extracolsep{\fill}}lcc@{}}
\toprule
Method & Audio & Visual \\
\midrule
\multicolumn{3}{@{}l}{\textit{CREMA-D}} \\
Joint & $0.1256\,\pm\,0.0450$ & $0.2122\,\pm\,0.0606$ \\
Multi-Loss & $0.0930\,\pm\,0.0776$ & $0.1336\,\pm\,0.0697$ \\
MIMO & $0.1540\,\pm\,0.0685$ & $0.1291\,\pm\,0.0729$ \\
MLA & $0.1101\,\pm\,0.0736$ & $0.1350\,\pm\,0.0939$ \\
MMPareto & $0.0688\,\pm\,0.0788$ & $0.0757\,\pm\,0.0400$ \\
MLGM & $0.1312\,\pm\,0.0972$ & $0.0505\,\pm\,0.0222$ \\
OGM-GE & $0.2801\,\pm\,0.1762$ & $0.2010\,\pm\,0.1087$ \\
\textbf{BiCOM} & $\mathbf{0.0078\,\pm\,0.0144}$ & $\mathbf{0.0130\,\pm\,0.0104}$ \\
\midrule
\multicolumn{3}{@{}l}{\textit{Kinetics-Sounds}} \\
Joint & $0.3952\,\pm\,0.0724$ & $0.3021\,\pm\,0.0941$ \\
Multi-Loss & $0.3578\,\pm\,0.1283$ & $0.3241\,\pm\,0.0923$ \\
MIMO & $0.3458\,\pm\,0.1782$ & $0.2811\,\pm\,0.1292$ \\
MLA & $0.1849\,\pm\,0.0571$ & $0.2132\,\pm\,0.0310$ \\
MMPareto & $0.4311\,\pm\,0.1282$ & $0.3473\,\pm\,0.0932$ \\
MLGM & $0.4313\,\pm\,0.1728$ & $0.2989\,\pm\,0.1192$ \\
OGM-GE & $0.4325\,\pm\,0.0579$ & $0.3889\,\pm\,0.0988$ \\
\textbf{BiCOM} & $\mathbf{0.0987\,\pm\,0.0345}$ & $\mathbf{0.1061\,\pm\,0.0149}$ \\
\bottomrule
\end{tabular*}
\end{table}

\paragraph{Longer, single-checkpoint continuations.}
An earlier diagnostic froze a selected BiCOM head and separately continued
each encoder. On CREMA-D, validation macro-F1 for audio started at 59.18,
peaked at 63.06, and ended at 58.92 after 144 extra epochs. For video the
corresponding values were 65.59, 67.84, and 64.95 after 58 epochs. Both
endpoints fell below their starting scores. The peaks describe intermediate
validation performance at unequal horizons.

\subsection{Fixed versus bilevel loss targets}
\label{sec:reference-schemes}

We compare fixed single-modality loss targets with
BiCOM's bilevel target estimation to assess the benefit
of adapting encoder training to the evolving fusion head.
Both variants use the same training program, fusion
architecture, learned missing-modality features, and
log-sum-exp aggregation.

In the fixed-target variant, the target losses are obtained
from separately trained masked single-modality models and
remain constant throughout multimodal training.
In the bilevel-target variant, auxiliary encoders estimate
the lowest attainable single-modality losses under the
current shared fusion head, as described in Section~3.
The bilevel variant also truncates negative estimated gaps
at zero and differentiates the auxiliary losses with respect
to the shared fusion parameters. Each variant selects its
penalty coefficient using validation data.
Thus, this comparison evaluates the combined effect of
bilevel target estimation and its associated gap handling.

\begin{table}[t]
\centering
\caption{\textbf{Fixed versus bilevel loss targets.}
Complete-input test macro-F1 (\%), mean $\pm$ sample SD
over five seeds. Both target variants use log-sum-exp
aggregation; full BiCOM uses the squared penalty.
Paired gains compare bilevel against fixed targets.}
\label{tab:reference-schemes}
\footnotesize
\setlength{\tabcolsep}{3pt}
\renewcommand{\arraystretch}{1.05}
\begin{tabular*}{\columnwidth}
{@{}l@{\extracolsep{\fill}}cc@{}}
\toprule
Method & CREMA-D & Kinetics-Sounds \\
\midrule
Fixed targets
  & $71.48\pm2.57$ & $60.05\pm0.45$ \\
Bilevel targets
  & $74.21\pm1.51$ & $62.17\pm0.91$ \\
Full BiCOM
  & $\mathbf{78.41\pm1.37}$
  & $\mathbf{62.42\pm1.03}$ \\
\midrule
Paired gain (pp)
  & $+2.74$ & $+2.12$ \\
Paired 95\% CI
  & $[0.66,\,4.81]$ & $[1.14,\,3.10]$ \\
Seeds improved
  & $5/5$ & $5/5$ \\
\bottomrule
\end{tabular*}
\end{table}

As shown in Table~\ref{tab:reference-schemes},
bilevel target estimation improves complete-input
macro-F1 in all five paired runs on both datasets.
The mean improvement over fixed targets is 2.74
points on CREMA-D and 2.12 points on Kinetics-Sounds,
with paired 95\% confidence intervals of
$[0.66,4.81]$ and $[1.14,3.10]$, respectively.
These results support adapting single-modality loss
targets to the current fusion head rather than relying
on fixed targets obtained before multimodal training.
The full BiCOM model further uses the squared
loss-gap penalty, evaluated separately in Section~4.6.

\noindent\textbf{Seed-specific fixed targets.}
We additionally examine whether the comparison depends
on how the fixed targets are obtained.
For each initialization, we freeze the initial shared
fusion head and missing-modality features, then train
each encoder separately for 20 epochs.
The lowest epoch-average training cross-entropy
is used as its fixed target throughout subsequent
multimodal training.
Both the fixed-target control and the bilevel-target
variant use log-sum-exp aggregation, with coefficients
selected on validation data using seed 999.

On Kinetics-Sounds, bilevel target estimation increases
mean complete-input macro-F1 from 59.51 to 62.17,
improving all five paired runs
($+2.65$ points; 95\% CI $[0.35,4.96]$).
On CREMA-D, the corresponding improvement is from
73.08 to 74.21 ($+1.14$ points), with gains in
three of five runs and a wider confidence interval
($[-2.30,4.57]$).
These additional comparisons show consistent benefits
on Kinetics-Sounds, while the improvement on CREMA-D
is less conclusive under seed-specific fixed targets.

\section{Five-dataset benchmark protocols and comparisons}\label{app:round2}

\subsection{Model selection and training records}
All methods were evaluated on a fixed test split for each task with seeds
999--1003. CREMA-D uses 6,028 training, 670 validation, and 744 test
examples. Kinetics-Sounds uses the 31-class IEMF split with 13,295 training,
1,477 validation, and 2,594 test examples. The two original BiCOM models
use AdamW, batch size 32 and a 20-epoch budget. The outer encoder and head
learning rates are $3\times10^{-4}$ and $3\times10^{-5}$ on both datasets.
The audio/video inner rates are $10^{-4}/(3\times10^{-4})$ on CREMA-D
and $9\times10^{-5}$ for each stream on Kinetics-Sounds. CREMA-D uses
five inner steps and penalty coefficient 1. Kinetics-Sounds uses one inner
step and coefficient 3. Four Kinetics-Sounds baselines (Joint, Multi-Loss,
MLGM and MIMO) use validation-reselected learning rates. The other three
original baselines use their recorded common-rate runs.

MOSI uses text and audio. We pool the original 1,283 training and 214
validation examples for stratified five-fold model selection grouped by
source video. The 686 test examples are held out.
Each method is then refit on the original training split for the median of
its five selected epoch counts. For BiCOM the selected epochs are 19, 5,
3, 9 and 15, giving a final duration of nine epochs. UR-Funny uses audio, video and text.
AV-MNIST uses ten digit classes and 54,000/6,000/10,000 examples in its
training/validation/test splits.

The complete-input comparison on MOSI, UR-Funny, and AV-MNIST uses 135
final models (nine methods, five seeds per dataset). On UR-Funny, Multi-Loss, MIMO, MLA, modality dropout, and
BiCOM have newly trained models. Joint, MMPareto, MLGM, and OGM-GE use the
five models per method from the earlier round of the same benchmark.
These five-seed results are separate
from the historical single-checkpoint comparisons. Tables~\ref{tab:round2-settings} and~\ref{tab:round2-seeds} give the training settings and per-seed results.

\begin{table*}[t]
\centering
\caption{\textbf{Model selection on the three additional benchmarks.} Learning rates are shown as encoder/head in units of $10^{-5}$. The last three columns count search or reference training runs separately from the five final models per method. Each MOSI candidate accounts for five folds.}
\label{tab:round2-settings}
\small
\setlength{\tabcolsep}{2pt}
\begin{tabular}{@{}lrrrcrrr@{}}
\toprule
& \multicolumn{3}{c}{Encoder/head learning rates} & MOSI & \multicolumn{3}{c}{Search/reference runs} \\
\cmidrule(lr){2-4}\cmidrule(lr){6-8}
Method & MOSI & UR-Funny & AV-MNIST & fixed epoch & MOSI & UR-Funny & AV-MNIST\\
\midrule
Joint & 10/10 & 10/1 & 10/1 & 10 & 25 & 1 & 3 \\
Multi-Loss & 5/0.5 & 5/5 & 30/3 & 8 & 25 & 6 & 3 \\
MIMO & 10/1 & 5/5 & 10/1 & 12 & 25 & 6 & 5 \\
MLA & 10/1 & 20/20 & 30/3 & 11 & 15 & 6 & 3 \\
MMPareto & 10/1 & 10/1 & 10/1 & 11 & 15 & 1 & 3 \\
MLGM & 5/0.5 & 10/1 & 10/1 & 6 & 25 & 1 & 3 \\
OGM-GE & 10/1 & 10/1 & 100/10 & 12 & 15 & 1 & 3 \\
Modality dropout & 10/1 & 10/1 & 30/3 & 7 & 30 & 6 & 6 \\
\midrule
\textbf{BiCOM} & 10/1 & 1/1 & 10/1 & 9 & 30 & 8 & 5 \\
\bottomrule
\end{tabular}

\vspace{3pt}
\begin{minipage}{0.97\textwidth}
\footnotesize
For BiCOM, $T=1$ throughout these three benchmarks. The penalty weights are
$3$, $10$, and $20$ for MOSI, UR-Funny, and AV-MNIST, respectively.
Inner learning rates in the same units as the table are $300/3$ (audio/text)
on MOSI, $10/30/3$ (audio/video/text) on UR-Funny, and $10/10$
(audio/video) on AV-MNIST. Modality dropout uses $p=0.5,0.3,0.5$,
respectively. For UR-Funny and AV-MNIST these dropout settings had the
highest validation score in the six-candidate grid.
MIMO uses $\lambda=10$ with $\mu=0.01,0.5,0.2$, respectively.
Multi-Loss uses $\lambda=1$, MLA uses $\alpha=0.001$, MMPareto
uses $\gamma=1.5$, MLGM uses $\alpha=0.8$ and $\beta_{\max}=2$,
and OGM-GE uses $\alpha=0.5$.
\end{minipage}
\end{table*}

\begin{table*}[t]
\centering
\caption{\textbf{Complete-input test macro-F1 by training seed (\%).}}
\label{tab:round2-seeds}
\scriptsize
\setlength{\tabcolsep}{5pt}
\begin{tabular}{@{}l*{5}{r}@{\hspace{6pt}}*{5}{r}@{\hspace{6pt}}*{5}{r}@{}}
\toprule
 & \multicolumn{5}{c}{MOSI} & \multicolumn{5}{c}{UR-Funny} & \multicolumn{5}{c}{AV-MNIST} \\
\cmidrule(lr){2-6}\cmidrule(lr){7-11}\cmidrule(lr){12-16}
Method & 999 & 1000 & 1001 & 1002 & 1003 & 999 & 1000 & 1001 & 1002 & 1003 & 999 & 1000 & 1001 & 1002 & 1003 \\
\midrule
Joint & 70.70 & 70.97 & 69.76 & 69.04 & 67.49 & 61.91 & 61.28 & 59.91 & 63.23 & 60.90 & 71.87 & 71.65 & 71.40 & 71.49 & 71.99 \\
Multi-Loss & 65.61 & 67.39 & 71.01 & 70.56 & 71.54 & 61.32 & 59.68 & 61.55 & 63.93 & 63.62 & 72.16 & 72.06 & 71.62 & 71.82 & 72.38 \\
MIMO & 67.62 & 67.40 & 67.96 & 70.30 & 70.12 & 62.25 & 61.38 & 60.81 & 63.71 & 65.40 & 71.98 & 72.29 & 72.26 & 71.79 & 72.06 \\
MLA & 70.68 & 69.21 & 60.43 & 69.68 & 61.90 & 60.95 & 60.49 & 59.39 & 61.00 & 62.05 & 70.37 & 70.46 & 70.66 & 70.22 & 70.31 \\
MMPareto & 69.51 & 71.43 & 65.98 & 66.00 & 72.43 & 60.59 & 61.54 & 61.30 & 60.62 & 62.90 & 72.14 & 72.01 & 71.67 & 72.01 & 72.23 \\
MLGM & 68.86 & 73.08 & 69.65 & 71.32 & 71.39 & 62.15 & 62.24 & 61.33 & 62.47 & 59.89 & 71.98 & 72.03 & 71.51 & 71.67 & 72.17 \\
OGM-GE & 70.09 & 68.29 & 69.58 & 68.86 & 71.17 & 62.26 & 62.08 & 61.00 & 63.87 & 60.67 & 72.06 & 71.94 & 72.41 & 71.70 & 72.45 \\
Modality dropout & 71.18 & 70.27 & 67.39 & 70.92 & 72.11 & 60.94 & 60.93 & 62.55 & 60.47 & 61.68 & 71.73 & 72.18 & 71.94 & 71.77 & 72.02 \\
\midrule
\textbf{BiCOM} & 70.51 & 72.41 & 70.57 & 69.96 & 69.93 & 63.85 & 64.44 & 63.47 & 64.91 & 64.64 & 72.31 & 72.57 & 71.96 & 71.63 & 72.24 \\
\bottomrule
\end{tabular}
\end{table*}

\subsection{Single-modality prediction analysis}
\label{app:single-modality}

To evaluate each frozen encoder, we fit a linear classifier to its
unscaled training features and select $C\in\{0.01,0.1,1,10\}$ by
validation macro-F1. For the deployment comparison in
Table~\ref{tab:r2-weaker}, we select a trained head (fusion or
modality-specific) for each model and seed by maximizing its minimum
validation macro-F1 across single-modality inputs. Ties favor the fusion head.
We then evaluate that head on each single-modality test input and take
the lowest score for the seed. BiCOM uses its auxiliary encoders only
during training and has only the fusion head at deployment.

\noindent\textbf{UR-Funny.}
With audio alone, BiCOM's trained fusion head gains 19.56 points over
Joint (Table~\ref{tab:r2-readouts}). The gains are 2.88 points with
video alone, 1.86 with text alone, and 2.82 with all three streams
(Table~\ref{tab:urfunny-avmnist}).

\noindent\textbf{AV-MNIST.}
With both inputs, BiCOM and MIMO achieve similar scores
(72.14 vs.\ 72.07, Table~\ref{tab:urfunny-avmnist}).
MIMO's separately trained audio head scores 41.91 with audio alone.
Table~\ref{tab:r2-readouts} shows that BiCOM's frozen audio probe leads
MIMO's by only 0.35 points (42.30 vs.\ 41.95), whereas its trained fusion
head leads by 10.73 points on the same input (42.19 vs.\ 31.46).
The two audio encoders therefore support similar linear-probe performance,
while the trained fusion heads differ in how effectively they use audio alone.

\begin{table*}[!htbp]
\centering
\caption{\textbf{Single-input prediction by readout.}
Test macro-F1 (\%), reported as mean $\pm$ sample SD over five seeds.
Fusion heads receive only the indicated input. Linear probes use frozen
audio features.}
\label{tab:r2-readouts}
\footnotesize
\setlength{\tabcolsep}{2.5pt}
\begin{tabular*}{\textwidth}{@{\extracolsep{\fill}}lrrrrrr@{}}
\toprule
 & \multicolumn{2}{c}{CREMA-D} & \multicolumn{2}{c}{UR-Funny, audio} & \multicolumn{2}{c}{AV-MNIST, audio} \\
\cmidrule(lr){2-3}\cmidrule(lr){4-5}\cmidrule(lr){6-7}
Method & Fusion, audio & Fusion, video & Fusion head & Linear probe & Fusion head & Linear probe \\
\midrule
Joint & $51.43\pm2.02$ & $46.89\pm2.55$ & $33.39\pm0.32$ & $51.79\pm10.75$ & $36.96\pm1.90$ & $41.82\pm0.16$ \\
Multi-Loss & $53.81\pm3.82$ & $57.72\pm3.49$ & $52.85\pm3.80$ & $60.66\pm0.79$ & $34.84\pm3.71$ & $42.31\pm0.27$ \\
MIMO & $51.76\pm1.72$ & $54.56\pm3.69$ & $53.77\pm2.41$ & $60.43\pm1.06$ & $31.46\pm0.77$ & $41.95\pm0.21$ \\
MLA & $53.38\pm3.37$ & $55.93\pm3.50$ & $33.39\pm0.32$ & $50.52\pm8.55$ & $39.65\pm0.82$ & $42.08\pm0.14$ \\
MMPareto & $55.78\pm2.01$ & $60.02\pm2.40$ & $34.65\pm2.94$ & $57.01\pm1.21$ & $36.89\pm2.49$ & $41.85\pm0.23$ \\
MLGM & $49.71\pm5.74$ & $59.18\pm3.84$ & $43.89\pm10.29$ & $58.20\pm2.06$ & $35.89\pm2.83$ & $41.76\pm0.39$ \\
OGM-GE & $47.23\pm3.61$ & $45.66\pm2.25$ & $35.25\pm2.13$ & $58.88\pm0.74$ & $33.50\pm2.26$ & $42.01\pm0.50$ \\
Modality dropout & $54.44\pm4.83$ & $57.10\pm1.10$ & $34.27\pm2.13$ & $58.46\pm2.56$ & $42.00\pm0.22$ & $42.09\pm0.33$ \\
\midrule
\textbf{BiCOM} & $60.31\pm1.35$ & $65.85\pm1.47$ & $52.95\pm3.46$ & $60.63\pm0.93$ & $42.19\pm0.33$ & $42.30\pm0.19$ \\
\bottomrule
\end{tabular*}
\end{table*}

\begin{table*}[!htbp]
\centering
\caption{\textbf{Fusion-head performance under different input settings on
UR-Funny and AV-MNIST.} Scores are mean test macro-F1 (\%) over five
seeds. In the half-missing setting, one modality is removed from half
of the test examples. Gains are computed from unrounded scores and
reported in percentage points.}
\label{tab:urfunny-avmnist}
\footnotesize
\setlength{\tabcolsep}{2.5pt}
\begin{tabular*}{\textwidth}{@{}l@{\extracolsep{\fill}}rrrrr@{}}
\toprule
& \multicolumn{3}{c}{UR-Funny} & \multicolumn{2}{c}{AV-MNIST} \\
\cmidrule(lr){2-4}\cmidrule(l){5-6}
Method & All three & Video only & Text only & Both inputs & Half missing \\
\midrule
Joint & 61.45 & 52.74 & 61.49 & 71.68 & 61.85 \\
MIMO & 62.71 & 51.75 & 60.94 & 72.07 & 61.53 \\
\textbf{BiCOM} & 64.26 & 55.62 & 63.35 & 72.14 & 63.02 \\
\midrule
& \multicolumn{3}{c}{BiCOM $-$ Joint} & \multicolumn{2}{c}{BiCOM $-$ MIMO} \\
Gain (pp) & $+2.82$ & $+2.88$ & $+1.86$ & $+0.07$ & $+1.49$ \\
\bottomrule
\end{tabular*}
\end{table*}

\begin{table*}[!htbp]
\centering
\caption{\textbf{Prediction from the lowest-scoring modality.}
Each entry is the five-seed mean $\pm$ sample SD of the per-seed minimum
test macro-F1 (\%) across single-modality inputs. Panel A uses the
validation-selected trained head. Panel B uses a separate linear probe
for each frozen encoder.}
\label{tab:r2-weaker}
\footnotesize
\setlength{\tabcolsep}{3.3pt}
\begin{tabular*}{\textwidth}{@{\extracolsep{\fill}}lrrrrr@{}}
\toprule
Method & CREMA-D & Kinetics-Sounds & MOSI & UR-Funny & AV-MNIST \\
\midrule
\multicolumn{6}{l}{\textit{A. Validation-selected trained readout}} \\
Joint & $46.89\pm2.55$ & $30.65\pm1.76$ & $30.92\pm0.00$ & $33.39\pm0.32$ & $36.96\pm1.90$ \\
Multi-Loss & $55.32\pm2.50$ & $39.26\pm0.71$ & $33.91\pm4.87$ & $53.74\pm1.19$ & $42.19\pm0.36$ \\
MIMO & $53.70\pm1.95$ & $40.63\pm1.68$ & $30.92\pm0.00$ & $54.88\pm2.15$ & $41.91\pm0.28$ \\
MLA & $53.98\pm3.27$ & $40.69\pm1.45$ & $30.92\pm0.00$ & $33.27\pm0.32$ & $42.08\pm0.21$ \\
MMPareto & $55.56\pm2.17$ & $39.75\pm0.46$ & $30.92\pm0.00$ & $37.36\pm6.83$ & $41.94\pm0.30$ \\
MLGM & $54.55\pm4.25$ & $39.34\pm0.93$ & $30.92\pm0.00$ & $46.03\pm9.70$ & $41.64\pm0.25$ \\
OGM-GE & $44.62\pm1.51$ & $31.35\pm1.58$ & $32.78\pm2.56$ & $35.25\pm2.13$ & $33.50\pm2.26$ \\
Modality dropout & $53.65\pm4.17$ & $37.70\pm1.53$ & $31.85\pm2.09$ & $34.27\pm2.13$ & $42.00\pm0.22$ \\
\midrule
\textbf{BiCOM} & $60.31\pm1.35$ & $38.75\pm1.02$ & $30.92\pm0.00$ & $52.37\pm3.23$ & $42.19\pm0.33$ \\
\midrule
\multicolumn{6}{l}{\textit{B. Linear probes on frozen encoders}} \\
Joint & $55.17\pm1.99$ & $40.60\pm1.18$ & $35.28\pm2.65$ & $51.28\pm10.31$ & $41.82\pm0.16$ \\
Multi-Loss & $58.57\pm1.67$ & $43.46\pm2.17$ & $44.97\pm1.88$ & $57.85\pm0.56$ & $42.31\pm0.27$ \\
MIMO & $58.40\pm1.29$ & $41.77\pm1.14$ & $30.92\pm0.00$ & $57.75\pm0.49$ & $41.95\pm0.21$ \\
MLA & $58.83\pm1.13$ & $42.94\pm1.15$ & $37.91\pm1.49$ & $50.52\pm8.55$ & $42.08\pm0.14$ \\
MMPareto & $58.63\pm1.26$ & $44.11\pm1.22$ & $33.47\pm2.36$ & $56.99\pm1.18$ & $41.85\pm0.23$ \\
MLGM & $59.33\pm1.22$ & $43.35\pm1.49$ & $44.33\pm1.18$ & $57.10\pm1.02$ & $41.76\pm0.39$ \\
OGM-GE & $55.78\pm2.10$ & $40.27\pm1.15$ & $34.50\pm3.60$ & $57.97\pm0.28$ & $42.01\pm0.50$ \\
Modality dropout & $58.39\pm2.41$ & $42.30\pm1.29$ & $31.50\pm1.31$ & $57.22\pm1.26$ & $42.09\pm0.33$ \\
\midrule
\textbf{BiCOM} & $60.38\pm1.59$ & $43.55\pm1.52$ & $34.29\pm3.13$ & $57.81\pm0.49$ & $42.30\pm0.19$ \\
\bottomrule
\end{tabular*}
\end{table*}

\subsection{Mixed-input evaluation and paired tests}

For the mixed-input condition we draw $\lfloor N/2\rfloor$ out of $N$ test
examples without replacement (mask seed 0), then choose one of their
modalities uniformly for removal. The other examples retain all inputs.
The same sample and modality assignments are used for every method and
training seed within a dataset. We compute a single macro-F1 over all $N$ predictions. For UR-Funny two
streams remain in each affected clip. BiCOM and modality dropout use
their learned missing-stream features. The other methods use training-set
mean features for missing streams. MLA retains its trained shared head
and entropy-weighted fusion.

Paired intervals and two-sided $t$-tests use the five within-seed
differences (BiCOM minus the baseline), with four degrees of freedom.
The intervals characterize training-seed variability on the fixed test
splits. A higher mean alone does not establish separation from the
runner-up. For complete inputs, we apply Holm correction over the seven
original baselines within each of the three additional datasets and
report the modality-dropout comparison separately without adjustment.
For half-missing inputs, the correction covers all eight baselines
within each of the five datasets (Table~\ref{tab:r2-stats}).

\begin{table*}[!htbp]
\centering
\caption{\textbf{Paired comparisons against BiCOM.}
Bold entries have Holm-adjusted $p<0.05$. The last row reports the
unadjusted complete-input comparisons with modality dropout.}
\label{tab:r2-stats}
\footnotesize
\setlength{\tabcolsep}{3.3pt}
\begin{tabular*}{\textwidth}{@{\extracolsep{\fill}}lrrrrrrrr@{}}
\toprule
 & \multicolumn{3}{c}{Complete inputs, Holm $p$} & \multicolumn{5}{c}{One stream removed in half the examples, Holm $p$} \\
\cmidrule(lr){2-4}\cmidrule(lr){5-9}
Baseline & MOSI & UR-Funny & AV-MNIST & CREMA-D & Kinetics-Sounds & MOSI & UR-Funny & AV-MNIST \\
\midrule
Joint & $.4572$ & $\mathbf{.01602}$ & $.157$ & $\mathbf{.002486}$ & $\mathbf{.01504}$ & $1$ & $.1243$ & $\mathbf{.006584}$ \\
Multi-Loss & $1$ & $.06362$ & $1$ & $\mathbf{.03333}$ & $\mathbf{.006394}$ & $1$ & $.1243$ & $\mathbf{.006584}$ \\
MIMO & $.636$ & $.08162$ & $1$ & $\mathbf{.02499}$ & $.4432$ & $1$ & $.1243$ & $\mathbf{.004238}$ \\
MLA & $.636$ & $\mathbf{.002435}$ & $\mathbf{.002788}$ & $\mathbf{.01017}$ & $.4432$ & $1$ & $\mathbf{.01421}$ & $\mathbf{.006584}$ \\
MMPareto & $1$ & $\mathbf{.01602}$ & $1$ & $.05131$ & $.06738$ & $1$ & $\mathbf{.00204}$ & $\mathbf{.006584}$ \\
MLGM & $1$ & $\mathbf{.0321}$ & $.3578$ & $.101$ & $\mathbf{.04639}$ & $1$ & $.1118$ & $\mathbf{.002714}$ \\
OGM-GE & $1$ & $\mathbf{.0321}$ & $1$ & $\mathbf{.002126}$ & $\mathbf{.02582}$ & $1$ & $.1243$ & $\mathbf{.01092}$ \\
Modality dropout & --- & --- & --- & $\mathbf{.03333}$ & $.08825$ & $1$ & $.1243$ & $.09315$ \\
\midrule
\multicolumn{9}{l}{Complete-input modality dropout (unadjusted)\quad MOSI $p=.7773$, UR-Funny $p=.006838$, AV-MNIST $p=.1637$.} \\
\bottomrule
\end{tabular*}
\end{table*}

\end{document}